\documentclass[10pt,twocolumn,letterpaper]{article}

\PassOptionsToPackage{table,xcdraw}{xcolor}
\usepackage[pagenumbers]{cvpr} 

\makeatletter
\iftoggle{cvprfinal}{%
  \patchcmd{\@maketitle}{\vskip .375in}{\vskip .375in\kern-37pt}{}{}%
  \patchcmd{\@maketitle}{\vspace*{24pt}}{\vspace*{51pt}}{}{}%
}{}
\makeatother

\usepackage{graphicx}
\usepackage{booktabs}
\usepackage{multirow}
\usepackage{xcolor}
\usepackage{amsmath}
\usepackage{pifont}
\usepackage{tabularx} 
\newcolumntype{Y}{>{\centering\arraybackslash}X}
\usepackage{float}
\usepackage{stfloats}
\usepackage{caption}
\usepackage{wrapfig}
\usepackage{enumitem}
\newcommand{\cmark}{\ding{51}}
\newcommand{\xmark}{\ding{55}}
\usepackage{makecell}
\usepackage{algorithm}
\usepackage{algpseudocode}
\usepackage[symbol]{footmisc}
\definecolor{linkpurple}{RGB}{160,110,230}

\definecolor{cvprblue}{rgb}{0.21,0.49,0.74}
\usepackage[pagebackref,breaklinks,colorlinks,allcolors=cvprblue]{hyperref}

\def\confName{CVPR}
\def\confYear{2027}

\title{Horizon4D: Scaling Text-Driven 4D Mesh Generation with \\ Compact Trajectory Voxel Latents}

\author{\smash{\raisebox{36pt}{\begin{tabular}[t]{c}
Zhangyu Jin$^{1}$ \quad
Chao Li$^{2}$ \quad
Xin Tong$^{2}$ \quad
Yuanming Hu$^{2}$ \quad
Andrew Feng$^{1}$\\[0.4em]
$^{1}$University of Southern California, Institute for Creative Technologies \qquad
$^{2}$Meshy AI
\\[0.4em] \href{https://jinzhangyu.github.io/projects/Horizon4D/}{\textcolor{linkpurple}{\textbf{https://jinzhangyu.github.io/projects/Horizon4D/}}}
\end{tabular}}}}

\begin{document}
\twocolumn[{%
\renewcommand\twocolumn[1][]{#1}%
\maketitle
\vspace{-20pt}
\begin{center}
    \captionsetup{type=figure}
    \centering
    \includegraphics[width=\textwidth]{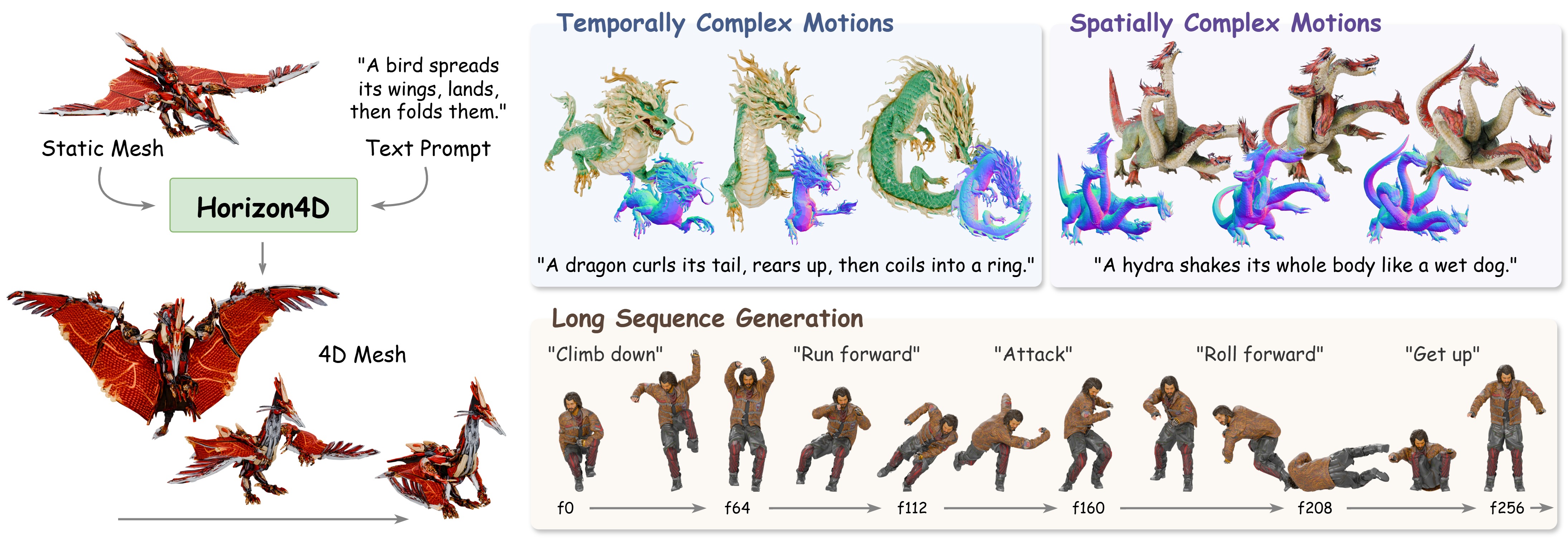}
    \vspace{-15pt}
    \caption{
    \textbf{Horizon4D.}
    Our framework generates 4D meshes from a static mesh and text prompts.
    It leverages both our proposed large-scale and diverse Horizon-1600h dataset and a highly compact yet faithful latent space from Trajectory Voxels.
    Together, they enable motions that are complex in both time and space.
    Furthermore, it follows sequential text prompts to generate coherent motions over long horizons.
    }
    \label{fig:teaser}
\end{center}%
\vspace{8pt}
}]

\begin{abstract}
Generating realistic 4D mesh animations from text is a significant challenge in 3D content creation.
While recent methods achieve promising results, they struggle to generate spatially and temporally complex motions over long sequences.
In this paper, we propose Horizon4D, a text-driven framework that achieves highly naturalistic and coherent 4D mesh animation.
We also curate Horizon-1600h, a new 4D mesh dataset created by designers and artists, offering greater duration and diversity than existing datasets.
First, we introduce Trajectory Voxels (T-Voxels), a 4D mesh representation that binds motion to both position and mesh connectivity, which supports spatially complex motions and allows touching surfaces to move independently while keeping the topology consistent.
Second, to handle dense meshes and long sequences, we compress T-Voxels in both space and time into a compact latent space, enabling scalable 4D generation.
Finally, the proposed architecture produces coherent long-sequence generation that follows sequential text prompts. 
Evaluations show superior performance compared to baselines in geometry fidelity, motion quality, and text alignment, for both short and long sequences.
\end{abstract}

\section{Introduction}

\begin{figure*}[t]
  \centering
  \includegraphics[width=\textwidth]{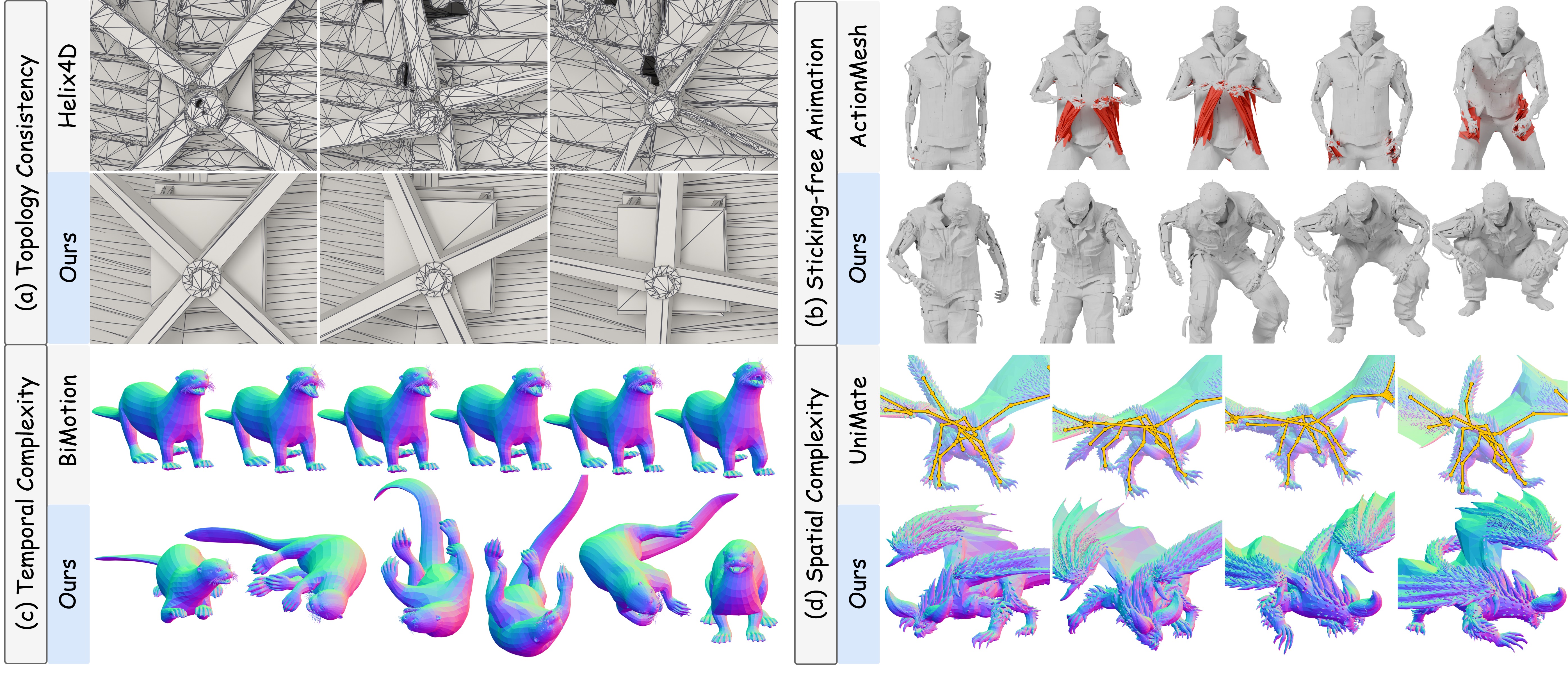}
  \vspace{-20pt}
  \caption{
  \textbf{Necessity of Our Method.}
\textit{(a) Topology Consistency:} Helix4D~\cite{yenphraphai2026helix4d} generates a new mesh per frame, while ours keeps the same topology over time.
\textit{(b) Sticking-free Animation:} ActionMesh~\cite{sabathier2026actionmesh} sticks separate connected components together (red), while ours does not.
\textit{(c) Temporally Complex Motions:} BiMotion~\cite{wang2026bimotion} mainly produces small amplitude motions, leaving the sea otter almost still; ours makes it roll over onto its back.
\textit{(d) Spatially Complex Motions:} UniMate~\cite{mou2026unimate} uses rigs with at most 70 bones (yellow), leaving no bones for the wing membranes, so its wings cannot fold. Our method drives up to 1.5M surface tokens and folds them naturally.
  }
  \label{fig:necessity_of_our_method}
\vspace{-5pt}
\end{figure*}

4D mesh generation~\cite{miao2025advances} aims to generate a sequence of 3D meshes over time, which is essential for games, films, and virtual reality.
While traditional rig-based animation has achieved production quality results, it heavily relies on manual rigging, skinning, and keyframing by skilled artists.
Recent learning-based methods \cite{wu2025animateanymesh, chen2026motion, sabathier2026actionmesh, wang2026bimotion, mou2026unimate, jiang2026mesh4d, ren2023dreamgaussian4d, ren2024l4gm, jiang2024animate3d} leverage large-scale data and diverse representations to generate 4D meshes directly from text or video.
Despite recent works, generating highly realistic 4D meshes still remains challenging due to the following difficulties:

\textbf{Representation Bottleneck in 4D Mesh Generation}.
A 4D mesh with fixed topology is a $V \times T \times 3$ tensor of vertex positions over time, which is high-dimensional and largely redundant.
Therefore, existing methods generate motion in compressed intermediate representations. However, none of these representations faithfully preserves spatially complex motions.
\textit{(1) Per-frame 3D Generation}. 
These methods~\cite{yenphraphai2026helix4d,li2025ss4d,chen2025v2m4,yin2026sculpt4d,yenphraphai2026shapegen4d,gong2025swit} synthesize a new mesh at every frame, which breaks topology consistency over time and leads to heavy storage and rendering overhead in real-world pipelines (Fig.~\ref{fig:necessity_of_our_method}a).
\textit{(2) Rig-based Generation}.
These approaches~\cite{mou2026unimate,gat2025anytop,chen2025topology,song2026puppeteer,xu2020rignet,song2025magicarticulate,zhang2026rigmo} drive the mesh through a sparse set of bones, which limits motion representation to the skeleton and fails to capture detailed or non-rigid deformations (Fig.~\ref{fig:necessity_of_our_method}d).
\textit{(3) Point-query Generation}.
These solutions~\cite{wu2025animateanymesh, wu2026animateanymesh++, wang2026bimotion, sabathier2026actionmesh, chen2026motion, jiang2026mesh4d} query motion by surface position with a fixed budget of tokens.
However, a hand resting on the body lies at nearly the same position as the body, so position-based queries cannot reliably assign them different motions.
When the hand moves away, the faces between them are stretched, which is a failure known as vertex sticking~\cite{yenphraphai2026helix4d} (Fig.~\ref{fig:necessity_of_our_method}b).
Recent work~\cite{wu2026animateanymesh++} injects mesh connectivity into attention to alleviate this issue, but only as a soft bias that does not guarantee separation.
To address these limitations, we propose Trajectory Voxels (T-Voxels) in Fig.~\ref{fig:t_voxel_repr_diagram}, which query motion by both position and connected component rather than by position alone, separating touching surfaces by construction.
In this way, our proposed representation preserves topology consistency, supports spatially complex motions, and avoids vertex sticking.

\textbf{Lack of Scale and Compactness}.
Beyond representation, existing methods~\cite{wu2025animateanymesh,chen2026motion,sabathier2026actionmesh,jiang2026mesh4d,yenphraphai2026helix4d,wang2026bimotion,mou2026unimate,li2025ss4d} still struggle to generate temporally complex motions over long horizons.
These limitations come from three critical weaknesses:
\textit{(1) Limited Data Scale}. 
Most existing 4D mesh datasets are collected from Objaverse~\cite{deitke2023objaverse} or Sketchfab~\cite{zhang2025texverse}, and thus share similarly limited duration and diversity (Tab.~\ref{tab:dataset_comparison}).
We observe that existing methods trained on these datasets fail to generate temporally complex motions (Fig.~\ref{fig:necessity_of_our_method}c).
\textit{(2) Lack of Space-Time Latent Compression}.
Most existing methods~\cite{yenphraphai2026helix4d,yin2026sculpt4d,sabathier2026actionmesh,chen2026motion,jiang2026mesh4d,mou2026unimate} encode each frame into latent tokens or a skeleton, which compresses space but keeps a separate latent for every frame.
Others~\cite{wu2025animateanymesh,wang2026bimotion} collapse an entire sequence into a single temporal token, which compresses time but represents space by a fixed number of tokens sampled from the surface.
A recent variant~\cite{wu2026animateanymesh++} encodes time chunk by chunk, but still represents space by sampled points.
As a result, none of these latents scales with both mesh resolution and sequence length.
\textit{(3) Restricted Long-Sequence Generation}.
For long-sequence inference, text-driven methods~\cite{wu2025animateanymesh,wang2026bimotion,mou2026unimate} only take the last frame of the previous clip as input, losing all preceding context and failing to produce coherent long animations.
Video-driven methods~\cite{sabathier2026actionmesh,chen2026motion} instead rely on external video generators for motion continuity, so their long-sequence quality is bounded by the video model.
In this work, we address these three limitations to generate spatially and temporally complex and coherent motions.

\begin{figure*}[t]
  \centering
  \includegraphics[width=0.97\textwidth]{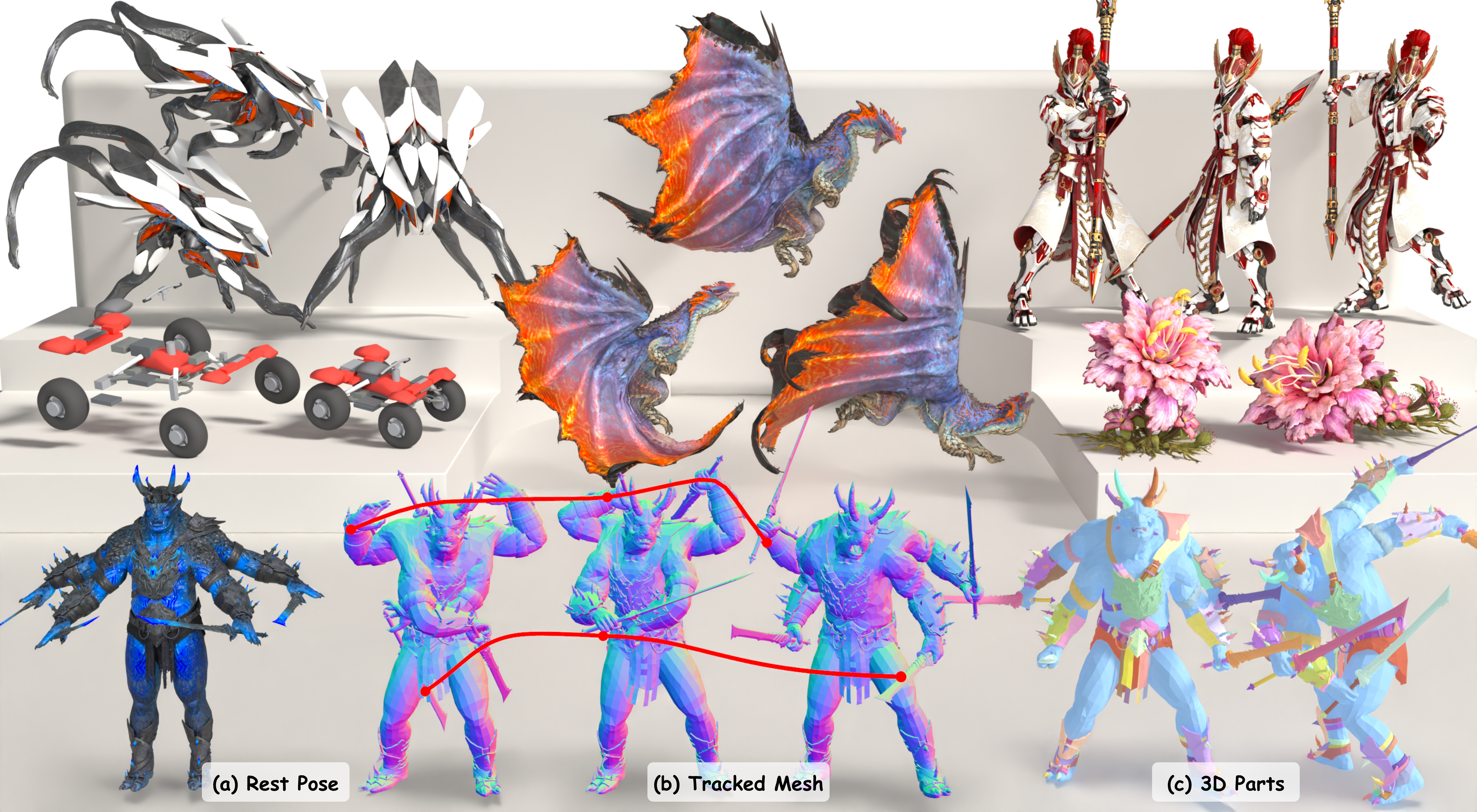}
  \caption{
\textbf{Horizon-1600h Dataset}.
We propose a 4D mesh dataset with 1,628 hours across 115K objects created by designers and artists. 
It provides (a) rest poses, (b) tracked meshes with per-vertex correspondence, and (c) 3D parts defined by designers and artists.
  }
  \label{fig:dataset_display_diagram}
  \vspace{-5pt}
\end{figure*}

To overcome these barriers, we present \textbf{Horizon4D}, a text-driven framework that animates a given static mesh with spatially and temporally complex motions.
Horizon4D is built on T-Voxels, which query motion by both position and connected component.
This preserves topology, supports spatially complex motions, and avoids vertex sticking between touching surfaces.
Horizon4D is further empowered by a spatio-temporally compressed latent space, which downsamples space by $16\times$ along each axis and folds every 16 frames into feature channels, so that spatially and temporally complex motions can be generated with 3D networks.
On this latent, we train a text-conditioned flow model that conditions each window on the last latent of the previous one, supporting long-sequence generation with sequential prompts.
Furthermore, we curate \textbf{Horizon-1600h} (Fig.~\ref{fig:dataset_display_diagram}), a 4D mesh dataset created by designers and artists, which substantially exceeds existing datasets in both duration and diversity.
Extensive experiments and user studies demonstrate that our framework outperforms prior methods in both quantitative metrics and qualitative results.
In summary, our main contributions are:

\textit{(1)} A large-scale and diverse 4D mesh dataset, Horizon-1600h, created by designers and artists, which substantially exceeds existing datasets in duration and diversity.

\textit{(2)} A Trajectory Voxel representation for 4D meshes, preserving topology, supporting spatially complex motions, and avoiding vertex sticking.

\textit{(3)} A spatially and temporally compressed latent space and flow matching framework that generates temporally complex motions with sequential text prompts.

\begin{table}[t]
\small
\setlength\tabcolsep{2pt}
\centering
\resizebox{\columnwidth}{!}{%
\begin{tabular}{ccccccc}
\toprule
\textbf{Dataset} & \textbf{Source} & \textbf{Hours} & \makecell{\textbf{Unique}\\\textbf{Objects}} & \makecell{\textbf{Tracked}\\\textbf{Mesh}} & \makecell{\textbf{Rig}\\\textbf{\& Skin}} & \makecell{\textbf{3D}\\\textbf{Parts}} \\
\midrule
Diffusion4D~\cite{liang2024diffusion4d}    & \multirow{7}{*}{\makecell{Community}} & 12  & 54K  & \xmark & \xmark & \xmark \\
DyMesh~\cite{wu2025animateanymesh}         &                            & 110 & 60K  & \cmark & \xmark & \xmark \\
Motion324~\cite{chen2026motion}            &                            & 11  & 16K  & \xmark & \xmark & \xmark \\
BIMO~\cite{wang2026bimotion}               &                            & 89  & 24K  & \xmark & \xmark & \xmark \\
UniML3D~\cite{mou2026unimate}              &                            & 14  & 6.7K & \xmark & \cmark & \xmark \\
ActionBench~\cite{sabathier2026actionmesh} &                            & 0.1 & 128  & \xmark & \xmark & \xmark \\
TexVerseAnim~\cite{zhang2025texverse}      &                            & 357 & 54K  & \cmark & \cmark & \xmark \\
\midrule
\textbf{Ours} & \cellcolor[HTML]{dae8fc}\textbf{Industry} & \cellcolor[HTML]{dae8fc}\textbf{1,628} & \cellcolor[HTML]{dae8fc}\textbf{115K} & \cellcolor[HTML]{dae8fc}\cmark & \cellcolor[HTML]{dae8fc}\cmark & \cellcolor[HTML]{dae8fc}\cmark \\
\bottomrule
\end{tabular}
}
\vspace{-5pt}
\caption{
\textbf{Comparison of 4D Mesh Datasets.}
}
\label{tab:dataset_comparison}
\vspace{-10pt}
\end{table}

\section{Related Work}

Our work builds on 4D mesh generation~\cite{wu2025animateanymesh,wang2026bimotion,sabathier2026actionmesh,chen2026motion,mou2026unimate,t2mo2026} and sparse voxel latents for 3D generation~\cite{xiang2026native,xiang2025structured,long2026lato}.
Existing approaches animate a given static mesh, driven by text~\cite{wu2025animateanymesh,wang2026bimotion,dai2025textmesh4d,t2mo2026}, videos~\cite{chen2026motion,sabathier2026actionmesh,jiang2026mesh4d,chen2025v2m4,yenphraphai2026shapegen4d}, or rigs~\cite{mou2026unimate,zhang2026rigmo}.
However, they suffer from vertex sticking and struggle with motions that are complex in time or space.
They are also trained on limited data and extend a sequence only from the last frame of the previous clip.
Sparse voxel latents are widely used for 3D generation and have recently been explored for 4D~\cite{li2025ss4d,yenphraphai2026helix4d,chen2026ditex4d,zhang2025gaussian}, but only with Gaussians or per-frame meshes without consistent topology.
We combine both directions with T-Voxels, which attach trajectories to sparse voxels and separate connected components.
This enables temporally and spatially complex motions over long horizons.
A comprehensive review is in Appendix~\ref{app:related_work}.

\section{Method}

An overview of \textbf{Horizon4D} is presented in Fig.~\ref{fig:model_arch}.
Sec.~\ref{sec:t_voxel_repr} introduces T-Voxels, our 4D mesh representation.
Sec.~\ref{sec:t_voxel_vae} explains the T-Voxel VAE, which compresses token trajectories into a compact latent space.
Finally, Sec.~\ref{sec:t_voxel_flow} details the T-Voxel Flow, which generates long horizon motions in this latent space.
More details can be found in Appendix~\ref{app:implementation_details}.


\begin{figure}[t]
  \centering
  \resizebox{\columnwidth}{!}{%
  \includegraphics[width=\textwidth]{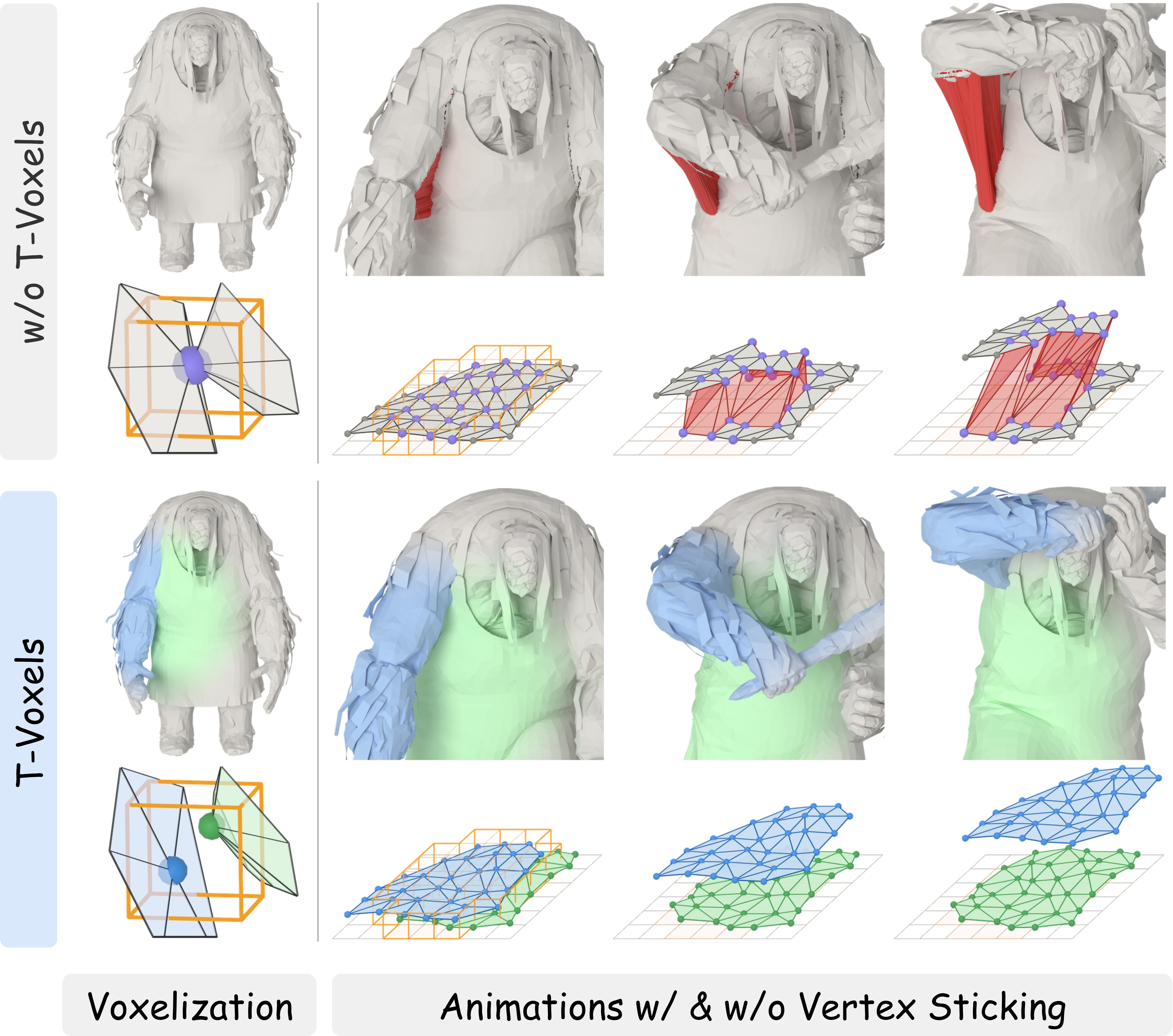}
  }
  \vspace{-12pt}
  \caption{
  \textbf{T-Voxel Representation}. 
  Without T-Voxels, touching surfaces share one token per voxel (purple), causing stretched faces (red).
  T-Voxels keep one token per connected component in each voxel (blue, green), avoiding vertex sticking.
}
  \label{fig:t_voxel_repr_diagram}
  \vspace{-5pt}
\end{figure}

\subsection{T-Voxel Representation}
\label{sec:t_voxel_repr}
A 4D mesh is a pair $(\mathbf{X},\mathcal{F})$, where $\mathbf{X}\in\mathbb{R}^{V\times T\times 3}$ stores the trajectories of $V$ vertices over $T$ frames and $\mathcal{F}\subseteq[V]^{3}$ is a set of triangles shared by all frames.
Methods without consistent topology~\cite{yenphraphai2026helix4d,li2025ss4d} fall outside this definition.
Following prior work~\cite{wang2026bimotion,chen2026motion}, we assume the static mesh $(\mathbf{X}^{s},\mathcal{F})$ is given, so only the displacement $\mathbf{X}-\mathbf{X}^{s}$ is modeled. 
$\mathbf{X}^{s}$ need not be a frame of the animation, and we use the rest pose of each asset provided by the dataset.

\textbf{T-Voxelization}. 
Given the static mesh $(\mathbf{X}^{s},\mathcal{F})$, we voxelize it on a grid of resolution $R\times R\times R$ and output $N$ tokens.
Each token has a voxel position $\mathbf{p}_i\in\mathbb{Z}^{3}$ and a connected component $c_i\in\mathbb{Z}$ (Fig.~\ref{fig:model_arch}a).
Tokens share the same $c_i$ if they are connected through the mesh. 
For example, the hand in Fig.~\ref{fig:model_arch}a is one connected component and the hammer is another.
Such components exist because artists typically create the hand and the hammer separately and then assemble them into one asset.
Most assets contain multiple connected components (Fig.~\ref{fig:dataset_display_diagram}c), but existing 4D mesh representations typically ignore this information.
For each voxel $v$, let $\mathcal{F}_v\subseteq\mathcal{F}$ be the faces that intersect it.
Sparse voxel representations~\cite{xiang2026native} create a single token from all of $\mathcal{F}_v$, so touching components share one token and the faces between them stretch when they move apart, causing vertex sticking (Fig.~\ref{fig:t_voxel_repr_diagram}).
We instead create one token for each connected component in $\mathcal{F}_v$, with up to $K$ tokens per voxel.
Each token stores its voxel as $\mathbf{p}_i$ and its connected component as $c_i$, so touching components get separate tokens and can move apart (Fig.~\ref{fig:t_voxel_repr_diagram}).
Each token is also bound to a face $f_i$ of its connected component with barycentric weights.

\textbf{Trajectory per Token}. 
Given the vertex trajectories $\mathbf{X}$, we compute a trajectory $\mathbf{d}_i\in\mathbb{R}^{F\times 3}$ for each token over a segment of $F$ frames (Fig.~\ref{fig:model_arch}b).
Each token moves with its face, and $\mathbf{d}_i$ is its displacement from the static position:
\begin{equation}
\mathbf{d}_i=\textstyle\sum_{j\in f_i} b_{i,j}\,(\mathbf{X}_j-\mathbf{X}^{s}_j),
\label{eq:traj}
\end{equation}
where $j$ runs over the three vertices of $f_i$ and $b_{i,j}$ are the barycentric weights.
When all $\mathbf{d}_i$ are zero, the 4D mesh stays in its static pose.

Together, the token set $\mathcal{S}=\{(\mathbf{p}_i,c_i,\mathbf{d}_i)\}_{i=1}^{N}$ forms the T-Voxel representation of a 4D mesh.
Each token also stores a sub-voxel offset computed from its own faces, so it lies on its own surface (Fig.~\ref{fig:model_arch}a).
T-Voxels are compatible with standard sparse voxels, since a voxel with a single connected component still holds exactly one token.
Tokens are defined once on the static mesh, so the topology is consistent across all frames.
Since $\mathbf{d}_i$ is a continuous value and not a grid coordinate, tokens can move beyond the bounding box of the static mesh, so large motions are supported without reducing the spatial resolution.
To animate the input mesh with its original topology, we map token trajectories back to vertex displacements by a least-squares fit and keep the faces $\mathcal{F}$ unchanged.
More details can be found in Appendix~\ref{app:t_voxel_repr_details}.

\subsection{T-Voxel VAE}
\label{sec:t_voxel_vae}
\begin{figure*}[t]
  \centering
  \includegraphics[width=\textwidth]{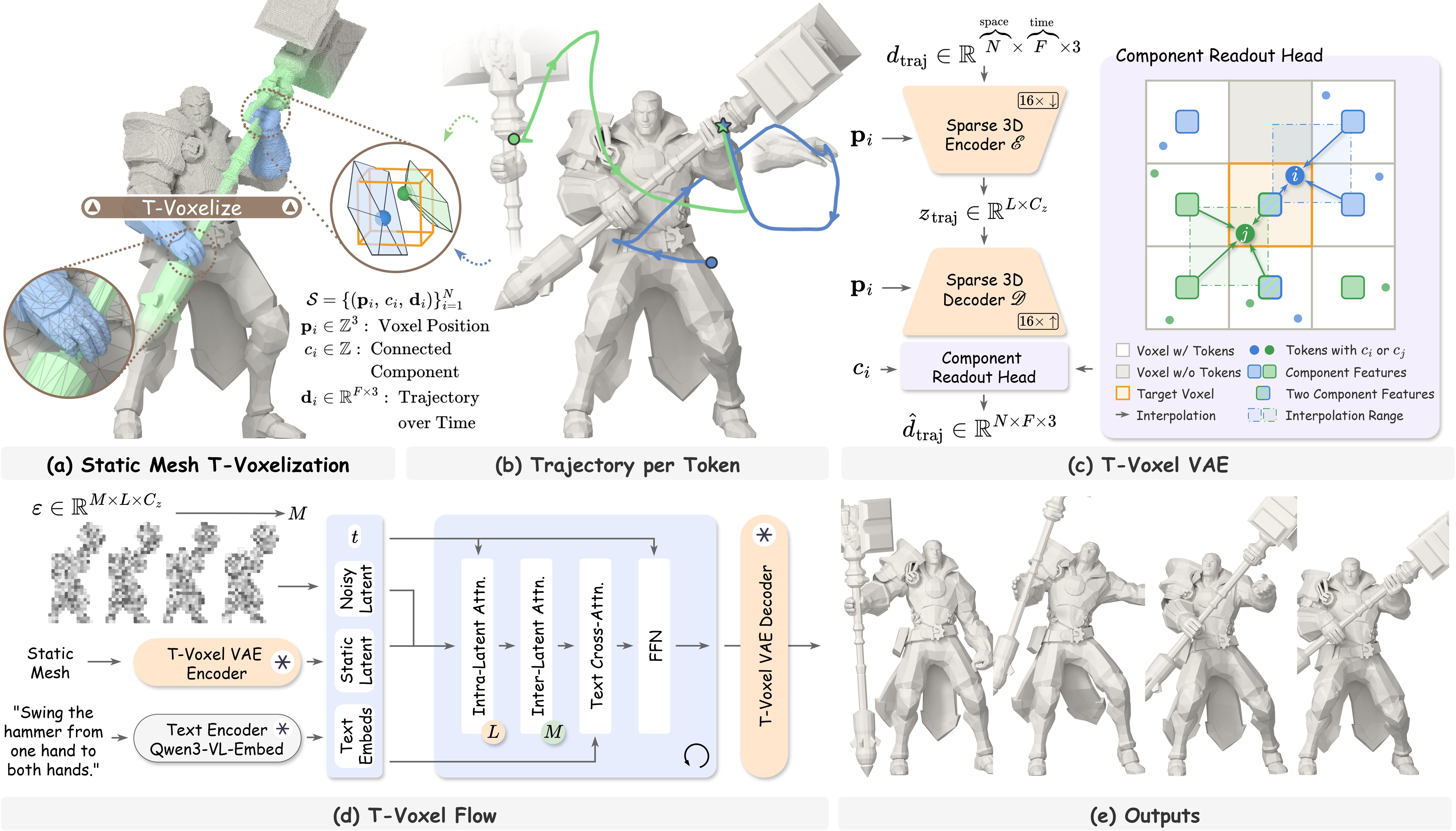}
  \caption{
  \textbf{Horizon4D Architecture.}
\textit{(a)} T-Voxelization turns a static mesh into tokens with a voxel position and a connected component.
\textit{(b)} Each token carries a trajectory over time.
\textit{(c)} The T-Voxel VAE compresses the trajectories into a compact latent and decodes each token only from its own connected component.
\textit{(d)} The T-Voxel Flow denoises $M$ latents conditioned on the static latent and text.
  }
  \label{fig:model_arch}
  \vspace{-5pt}
\end{figure*}

Token trajectories are high-dimensional, with up to millions of tokens over many frames, which makes direct generation impractical.
We therefore design the T-Voxel VAE to compress them into a latent space that is compact in both space and time (Fig.~\ref{fig:model_arch}c).
For each segment of $F$ frames, it encodes $\mathbf{d}_{\text{traj}}\in\mathbb{R}^{N\times F\times 3}$ into a latent $\mathbf{z}_{\text{traj}}\in\mathbb{R}^{L\times C_z}$.

\textbf{3D VAE for 4D Motion}.
We fold the $F$ frames of a segment into feature channels, so that we can use a purely 3D sparse VAE to compress 4D motion.
Since consecutive frames are highly correlated, we describe each trajectory as a weighted sum of $F$ fixed waves over the segment, i.e., sinusoids from slow to fast.
Stacking them as the columns of an orthonormal matrix $\boldsymbol{\Psi}\in\mathbb{R}^{F\times F}$ gives
\begin{equation}\tilde{\mathbf{d}}_i=\boldsymbol{\Psi}^{\top}\mathbf{d}_i,\qquad \mathbf{d}_i=\boldsymbol{\Psi}\,\tilde{\mathbf{d}}_i,\label{eq:basis}\end{equation}
where the weights $\tilde{\mathbf{d}}_i\in\mathbb{R}^{F\times 3}$ serve as the channels of the token.
As a voxel may hold several tokens, the encoder reads the one with the largest surface area, so its input is a standard sparse 3D grid.
We adopt the SC-VAE architecture of TRELLIS.2~\cite{xiang2026native} and train it from scratch.
Our encoder $\mathcal{E}$ downsamples the grid by $16\times$ and outputs a latent without a temporal axis on the $L$ occupied voxels of the coarse grid, $\mathbf{z}_{\text{traj}}=\mathcal{E}(\tilde{\mathbf{d}}_{\text{traj}},\mathbf{p})$.
Our decoder $\mathcal{D}$ mirrors the encoder to restore the resolution and outputs $\{\mathbf{h}_v\}=\mathcal{D}(\mathbf{z}_{\text{traj}},\mathbf{p})$, where $\mathbf{h}_v$ is the feature of voxel $v$.
Since the static mesh is given, $\mathbf{p}$ already tells which child voxels are occupied at every upsampling step, so the decoder does not need to predict occupancy.
The trajectories of all $N$ tokens are then recovered from $\{\mathbf{h}_v\}$ by the readout described below.

\textbf{Component Readout}.
The decoder gives one feature $\mathbf{h}_v$ per voxel, but a voxel may hold tokens from several connected components.
If these tokens all read $\mathbf{h}_v$, they receive the same motion and stick together again.
We therefore build a feature for each voxel-component pair $(v,c)$:
\begin{equation}\mathbf{h}_{v,c}=\mathbf{h}_v+\mathbf{W}\,\bar{\mathbf{h}}_c,\label{eq:compfeat}\end{equation}
where $\bar{\mathbf{h}}_c$ is the mean of $\mathbf{h}_v$ over the entire component $c$, which serves as its identity, and $\mathbf{W}$ is a linear layer.
An MLP maps $\mathbf{h}_{v,c}$ to an affine motion $(\mathbf{A}_{v,c},\mathbf{t}_{v,c})$ for each of the $F$ waves.
Token $i$ then interpolates them over the eight voxels $\mathcal{V}_i$ whose centers enclose it:
\begin{equation}
\hat{\mathbf{d}}_i=\boldsymbol{\Psi}\,\textstyle\sum_{v\in\mathcal{V}_i} w_{i,v}\,\bigl(\mathbf{A}_{v,c_i}\,\mathbf{o}_{i,v}+\mathbf{t}_{v,c_i}\bigr),\label{eq:readout}
\end{equation}
where $\mathbf{o}_{i,v}$ is the offset of the token from the center of voxel $v$, and $w_{i,v}$ are the trilinear coefficients, set to zero for voxels without component $c_i$ and renormalized.
Tokens of different components in the same voxel thus read different features and can move apart, while the motion within a component stays continuous (Fig.~\ref{fig:model_arch}c).

\textbf{Multi-Scale Readout}.
A motion contains both large movements and small surface details.
At the finest resolution, the eight voxels around a token cover only a tiny region, which makes large movements hard to represent.
We apply the Component Readout at each of the $S$ resolutions of the decoder and sum the results:
\begin{equation}\hat{\mathbf{d}}_i=\textstyle\sum_{\ell=1}^{S}\lambda_\ell\,\hat{\mathbf{d}}_i^{(\ell)},\label{eq:multiscale}\end{equation}
where $\hat{\mathbf{d}}_i^{(\ell)}$ is given by Eq.~\eqref{eq:readout} using the voxel features of the decoder at resolution $\ell$, from coarsest (\mbox{$\ell=1$}) to finest (\mbox{$\ell=S$}), and $\lambda_\ell=2^{S-\ell}$ is a fixed factor.
Coarse resolutions thus capture large movements, and fine resolutions add local corrections.
During training, each resolution is supervised on the residual left by the coarser ones.

\textbf{Inter-Latent Mixer}.
The VAE above handles a single segment of $F$ frames, while we aim to encode and decode $M$ consecutive segments, i.e., $M\times F$ frames.
Decoding these segments independently leaves the motion discontinuous at their boundaries.
We therefore add a tiny mixer $g$, an MLP with a single hidden layer, that lets each component feature see the same feature in the previous and next segments before the readout MLP:
\begin{equation}\mathbf{h}^{(m)}_{v,c}\leftarrow\mathbf{h}^{(m)}_{v,c}+g\bigl(\mathbf{h}^{(m-1)}_{v,c},\,\mathbf{h}^{(m)}_{v,c},\,\mathbf{h}^{(m+1)}_{v,c}\bigr),\label{eq:mixer}\end{equation}
where the superscript $(m)$ denotes the $m$-th segment.
The mixer is zero-initialized and trained together with the readout MLP while the encoder and decoder are frozen, so the latent space is unchanged and the motion becomes more continuous across boundaries.

We train the VAE with $L_1$ losses on the positions, velocities, and accelerations of the tokens, edge and normal losses on the surface, and a small KL term.
Overall, the T-Voxel VAE compresses space by $16\times$ per axis and folds every $F$ frames into a single latent, yielding a highly compact latent space.
More details can be found in Appendix~\ref{app:t_voxel_vae_details}.

\begin{table*}[t]
\small
\setlength\tabcolsep{2pt}
\centering
\resizebox{\textwidth}{!}{%
\begin{tabular}{ccccccccccccccccccc}
\toprule
\multicolumn{1}{c}{\multirow{2}{*}[-0.5ex]{\textbf{Method}}} & \multicolumn{3}{c}{\textbf{Spatial}} & \multicolumn{3}{c}{\textbf{Temporal}} & \multicolumn{4}{c}{\textbf{\textit{T} = 16}} & \multicolumn{4}{c}{\textbf{\textit{T} = 64}} & \multicolumn{4}{c}{\textbf{\textit{T} = 256}} \\
\cmidrule(lr){2-4} \cmidrule(lr){5-7} \cmidrule(lr){8-11} \cmidrule(lr){12-15} \cmidrule(lr){16-19}
 & \textbf{\#Token} & \textbf{\#Input} & {\boldmath$f_{\mathrm{down}}$} & \textbf{\#Token} & \textbf{\#Frm} & {\boldmath$f_{\mathrm{down}}$}
 & \textbf{L1}$\downarrow$ & \textbf{DS}$\downarrow$ & \textbf{PSNR}$\uparrow$ & \textbf{LPIPS}$\downarrow$
 & \textbf{L1}$\downarrow$ & \textbf{DS}$\downarrow$ & \textbf{PSNR}$\uparrow$ & \textbf{LPIPS}$\downarrow$
 & \textbf{L1}$\downarrow$ & \textbf{DS}$\downarrow$ & \textbf{PSNR}$\uparrow$ & \textbf{LPIPS}$\downarrow$ \\
\midrule
AnimateAnyMesh~\cite{wu2025animateanymesh}          & 1.2K & 17K & -- & 1 & 16  & -- & 1.15 & 0.013 & 34.20 & 0.009 & 4.87 & 0.037 & 28.19 & 0.027 & 21.30 & 0.098 & 22.73 & 0.068 \\
\midrule
\multirow{2}{*}{BiMotion~\cite{wang2026bimotion}} & 0.5K   & 4K  & -- & 1 & $T$ & -- & 3.61 & 0.036 & 27.01 & 0.026 & 5.66 & 0.046 & 25.93 & 0.033 & 19.66 & 0.094 & 22.54 & 0.067 \\
                          & 1K     & 8K  & -- & 1 & $T$ & -- & 3.31 & 0.031 & 27.65 & 0.022 & 5.37 & 0.041 & 26.42 & 0.030 & 19.45 & 0.090 & 22.65 & 0.066 \\
\midrule
\textbf{Ours} & \textbf{1K} & \textbf{459K} & \textbf{16$\times$} & {\boldmath$T$}\textbf{/16} & {\boldmath$T$} & \textbf{16$\times$}
& \cellcolor[HTML]{dae8fc}\textbf{0.72} & \cellcolor[HTML]{dae8fc}\textbf{0.009} & \cellcolor[HTML]{dae8fc}\textbf{35.71} & \cellcolor[HTML]{dae8fc}\textbf{0.005}
& \cellcolor[HTML]{dae8fc}\textbf{0.70} & \cellcolor[HTML]{dae8fc}\textbf{0.009} & \cellcolor[HTML]{dae8fc}\textbf{35.85} & \cellcolor[HTML]{dae8fc}\textbf{0.005}
& \cellcolor[HTML]{dae8fc}\textbf{0.77} & \cellcolor[HTML]{dae8fc}\textbf{0.011} & \cellcolor[HTML]{dae8fc}\textbf{35.04} & \cellcolor[HTML]{dae8fc}\textbf{0.008} \\
\bottomrule
\end{tabular}
}
\vspace{-5pt}
\caption{
\textbf{Comparison of 4D Mesh VAE Reconstruction Results.}
\#Input denotes the number of input vertices or sampled points,
\#Frm the number of frames,
and $f_{\text{down}}$ the downsampling factor.
DS is DreamSim~\cite{fu2023dreamsim}.
PSNR and LPIPS are computed on rendered normal maps.
}
\label{tab:vae_comparison}

\bigskip 

\small
\setlength\tabcolsep{4pt}
\centering
\resizebox{\textwidth}{!}{%
\begin{tabular}{cccccccccccccc}
\toprule
\multicolumn{1}{c}{\multirow{3}{*}[-0.8ex]{\textbf{Method}}} & \multirow{3}{*}[-0.8ex]{\textbf{Condition}} & \multicolumn{6}{c}{\textbf{\textit{T} = 64}} & \multicolumn{6}{c}{\textbf{\textit{T} = 256}} \\
\cmidrule(lr){3-8} \cmidrule(lr){9-14}
 & & \textbf{Alignment} & \multicolumn{3}{c}{\textbf{Geometry Fidelity}} & \multicolumn{2}{c}{\textbf{VLM Judge}} & \textbf{Alignment} & \multicolumn{3}{c}{\textbf{Geometry Fidelity}} & \multicolumn{2}{c}{\textbf{VLM Judge}} \\
\cmidrule(lr){3-3} \cmidrule(lr){4-6} \cmidrule(lr){7-8} \cmidrule(lr){9-9} \cmidrule(lr){10-12} \cmidrule(lr){13-14}
 & & \textbf{CLIP-T}$\uparrow$ & \textbf{DS}$\downarrow$ & \textbf{FVD}$\downarrow$ & \textbf{CD-3D}$\downarrow$ & \textbf{MQ}$\uparrow$ & \textbf{TA}$\uparrow$ & \textbf{CLIP-T}$\uparrow$ & \textbf{DS}$\downarrow$ & \textbf{FVD}$\downarrow$ & \textbf{CD-3D}$\downarrow$ & \textbf{MQ}$\uparrow$ & \textbf{TA}$\uparrow$ \\
\midrule
AnimateAnyMesh~\cite{wu2025animateanymesh} & 3D + Text  & 0.221 & 0.234 & 476.3 & 0.1029 & 2.0\%  & 1.7\%  & 0.223 & 0.238 & 285.1 & 0.0996 & 12.7\% & 14.7\% \\
Motion 3-to-4~\cite{chen2026motion}        & 3D + T2V$^{*}$   & 0.219 & 0.229 & 232.4 & 0.0987 & 15.3\% & 14.7\% & 0.207 & 0.283 & 156.9 & 0.1007 & 7.3\%  & 7.3\%  \\
ActionMesh~\cite{sabathier2026actionmesh}  & 3D + T2V$^{*}$   & 0.223 & 0.235 & 223.4 & 0.0994 & 28.0\% & 22.3\% & 0.213 & 0.274 & 137.6 & 0.0952 & 11.3\% & 10.7\% \\
BiMotion~\cite{wang2026bimotion}           & 3D + Text  & 0.220 & 0.227 & 388.2 & 0.0997 & 3.3\%  & 4.0\%  & 0.224 & 0.228 & 230.6 & 0.0982 & 12.7\% & 8.7\%  \\
UniMate~\cite{mou2026unimate}              & Rig + Text & 0.223 & 0.221 & 282.2 & 0.0992 & 7.7\%  & 7.7\%  & 0.222 & 0.230 & 176.4 & 0.0985 & 16.3\% & 15.0\% \\
\midrule
\textbf{Ours} & 3D + Text
& \cellcolor[HTML]{dae8fc}\textbf{0.226} & \cellcolor[HTML]{dae8fc}\textbf{0.175} & \cellcolor[HTML]{dae8fc}\textbf{124.3} & \cellcolor[HTML]{dae8fc}\textbf{0.0844} & \cellcolor[HTML]{dae8fc}\textbf{43.7\%} & \cellcolor[HTML]{dae8fc}\textbf{49.7\%}
& \cellcolor[HTML]{dae8fc}\textbf{0.224} & \cellcolor[HTML]{dae8fc}\textbf{0.189} & \cellcolor[HTML]{dae8fc}\textbf{63.4} & \cellcolor[HTML]{dae8fc}\textbf{0.0826} & \cellcolor[HTML]{dae8fc}\textbf{39.7\%} & \cellcolor[HTML]{dae8fc}\textbf{43.7\%} \\
\bottomrule
\end{tabular}
}
\vspace{-5pt}
\caption{
\textbf{Comparison of 4D Mesh Generation Results.}
Methods $^{*}$ are driven by videos generated from text prompts with Wan2.2~\cite{wan2025wan}.
}
\label{tab:4d_gen_comparison}
\vspace{-5pt}
\end{table*}

\subsection{T-Voxel Flow}
\label{sec:t_voxel_flow}
We then design the T-Voxel Flow to generate spatially and temporally coherent motions over long horizons (Fig.~\ref{fig:model_arch}d).
It takes text prompts and the static mesh as conditions, and denoises noise $\varepsilon\in\mathbb{R}^{M\times L\times C_z}$ into $M$ consecutive latents $\mathbf{z}\in\mathbb{R}^{M\times L\times C_z}$, where each latent is the $\mathbf{z}_{\text{traj}}$ of one segment, so the output covers $M\times F$ frames.
The noise lies on the $L$ coarse voxels given by $\mathbf{p}$.
Since $\mathbf{p}$ lacks the detailed shape, we encode the static mesh with zero motion by the frozen $\mathcal{E}$ into a static latent $\mathbf{z}^{s}\in\mathbb{R}^{L\times C_z}$.
A mask $\boldsymbol{\mu}\in\{0,1\}^{M}$ further marks each latent as either given as input or to be generated.
The flow model $v_\theta$ takes them together with the noisy latent and predicts the velocity:
\begin{equation}
\mathbf{v}=v_\theta\bigl(\mathbf{z}_t,\ \mathbf{z}^{s},\ \boldsymbol{\mu},\ t,\ \mathbf{e}\bigr)\in\mathbb{R}^{M\times L\times C_z},\label{eq:flow}
\end{equation}
where $\mathbf{z}_t$ is the noisy latent at flow time $t$ and $\mathbf{e}$ denotes the text embeddings.
Instead of full 4D attention over all $M\times L$ tokens, we apply intra-latent attention among the $L$ tokens of each latent and inter-latent attention among the $M$ tokens that share a voxel, which together cover space and time.
To go beyond $M$ latents, we generate window by window, where each new window takes the last latent of the previous window as its given initial latent and generates the rest.
Each window takes its own text prompt, which composes temporally complex motions from simple actions.
We randomly replace the initial latent with its clean value during training, mark it in $\boldsymbol{\mu}$, and exclude it from the loss.


\begin{figure*}[t]
  \centering
  \includegraphics[width=\textwidth]{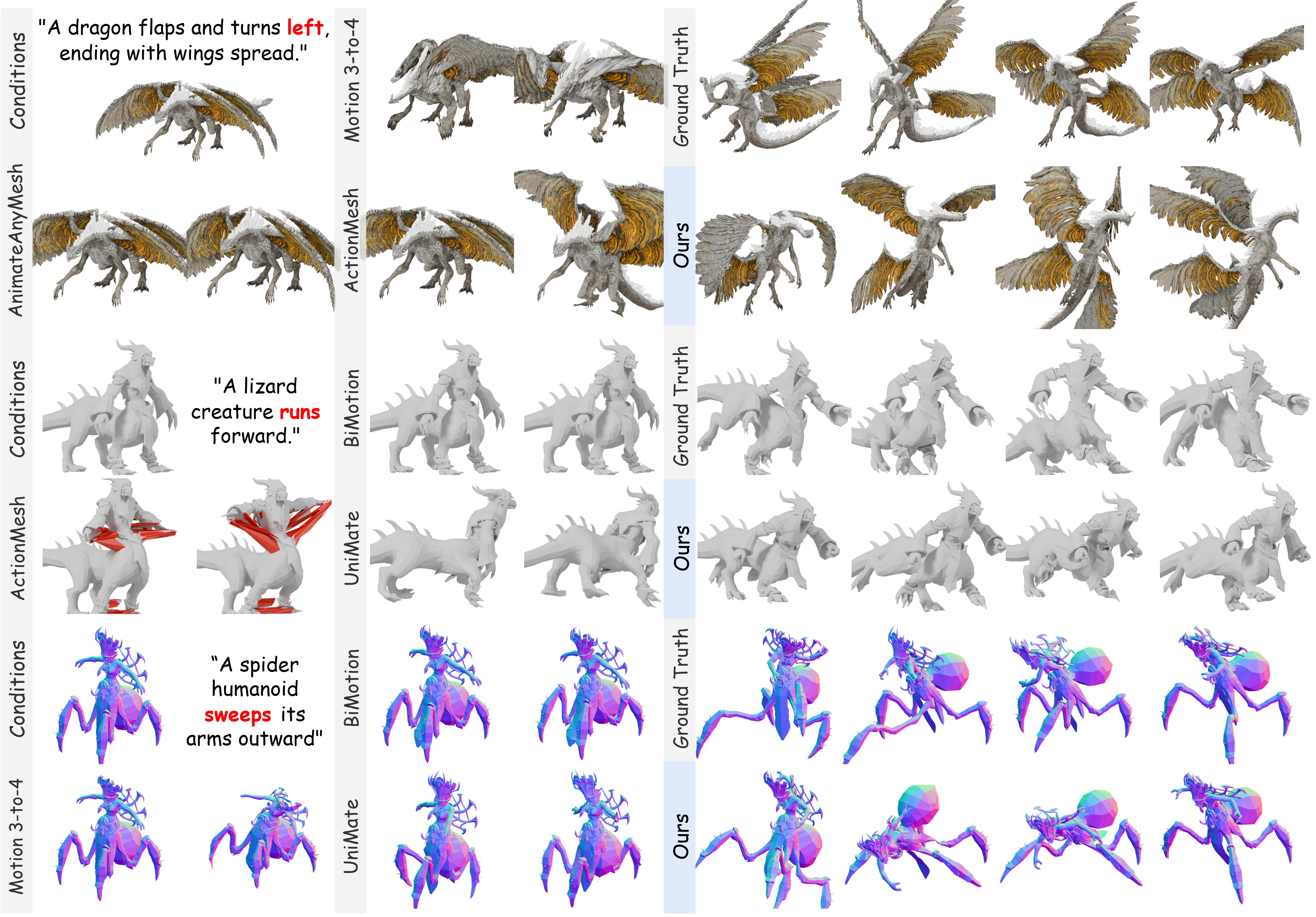}
  \caption{
  \textbf{Qualitative Comparisons.}
  Given a static mesh and a text prompt, we compare Horizon4D with existing methods and the ground truth.
  Existing methods produce static motions, distorted shapes, or stretched faces.
  In contrast, Horizon4D generates naturalistic motions.
  }
  \label{fig:main_comparisons}
  \vspace{-5pt}
\end{figure*}

\section{Dataset}

Existing 4D mesh datasets are collected from Objaverse~\cite{deitke2023objaverse} and Sketchfab, which limits both their duration and diversity (Tab.~\ref{tab:dataset_comparison}).
We therefore curate Horizon-1600h (Fig.~\ref{fig:dataset_display_diagram}), an internal dataset created by designers and artists, which contains 1,628 hours of animation over 115K unique objects.
Each object provides a rest pose, tracked meshes with per-vertex correspondence, and 3D parts created separately by artists, which form the connected components used by T-Voxels.
More details are in Appendix~\ref{app:dataset_details}.

\section{Experiments}
We evaluate Horizon4D through quantitative comparisons (Sec.~\ref{sec:quant_result}), qualitative results (Sec.~\ref{sec:qual_result}), and ablation studies (Sec.~\ref{sec:abaltion_studies}).
Additional experimental results, dataset information, and evaluation details are given in Appendix~\ref{app:add_exp_results}, \ref{app:dataset_details}, and \ref{app:eval_details}.
Extra visualizations are provided in Appendix~\ref{app:add_vis}.

\subsection{Quantitative Results}
\label{sec:quant_result}

\textbf{4D Mesh VAE Reconstruction}.
T-Voxel VAE achieves the lowest errors on all metrics at each sequence length in the Tab.~\ref{tab:vae_comparison}.
We compress a much denser input by $16\times$ in both space and time.
As the sequence grows, the errors of existing VAEs increase rapidly, while ours remain stable.
These results show that T-Voxel VAE is both compact and faithful.

\textbf{Text-to-4D Mesh Generation}.
We then evaluate text-to-4D mesh generation on our test set in Tab.~\ref{tab:4d_gen_comparison}.
We achieve superior text alignment, geometry fidelity, and VLM judge scores at each sequence length.
Since existing methods output different numbers of frames, we resample their results to the same length and chain multiple runs to reach $T{=}256$.
More evaluation details can be found in Appendix~\ref{app:eval_details}.

\textbf{Zero-shot Generalization}.
We further evaluate the generalizability on ActionBench~\cite{sabathier2026actionmesh} in Tab.~\ref{tab:zero_shot}.
All methods are evaluated at $T{=}64$, and the training sets of methods marked with $\dagger$ partially overlap with this benchmark, while it is out-of-distribution for ours.
Even so, we achieve superior text alignment, and VLM judge scores, with competitive geometry fidelity.
Our method generalizes well to unseen assets.

\textbf{User Study}.
We further conduct a user study with 46 Prolific~\cite{palan2018prolific} participants in Tab.~\ref{tab:user_study}.
A chi-square power analysis supports the adequacy of this sample size, yielding over 99.9\% power at $\alpha=0.05$ for the smallest observed effect (Cohen's $w=1.7$).
Participants prefer Horizon4D across all four criteria.
More details can be found in Appendix~\ref{app:add_exp_results}.


\begin{figure*}[t]
  \centering
  \includegraphics[width=\textwidth]{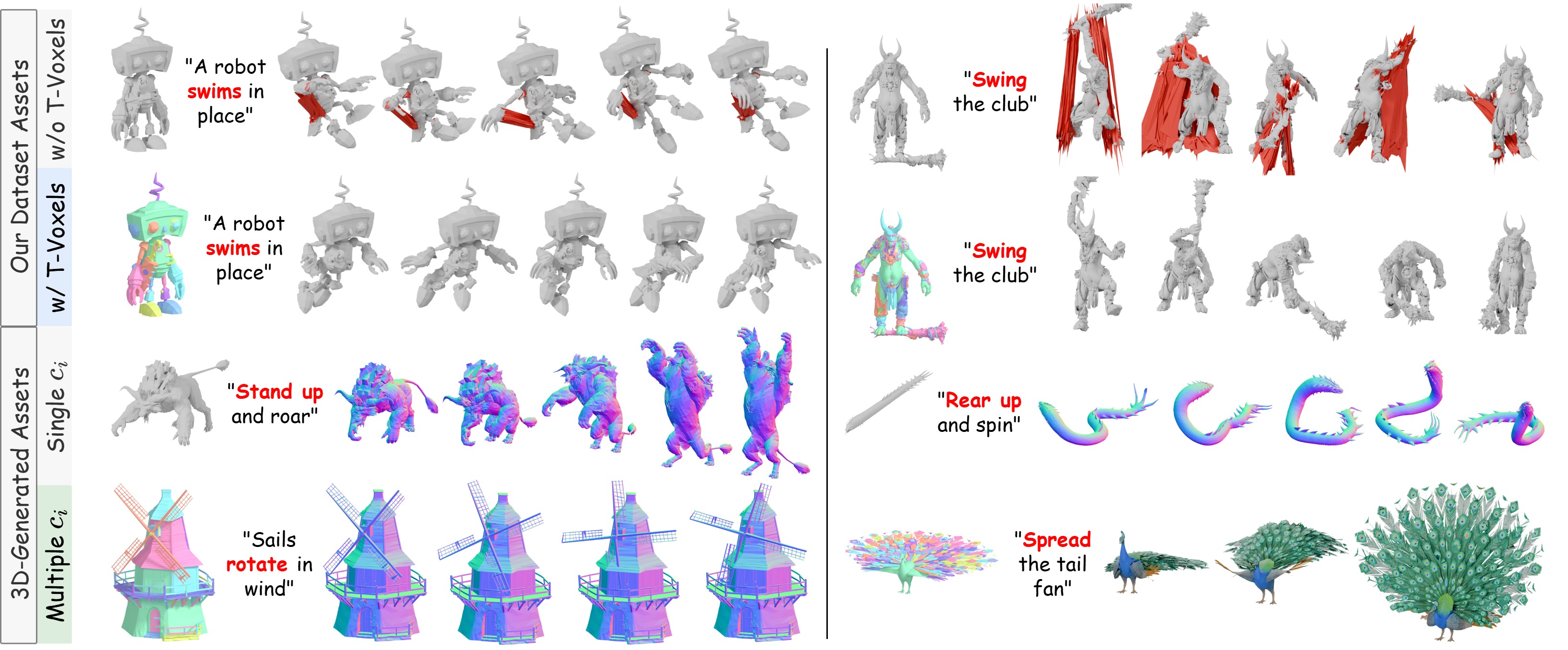}
  \vspace{-15pt}
  \caption{
  \textbf{Advanced Generation Capabilities.}
On assets from our dataset, removing T-Voxels causes vertex sticking (red), while ours lets connected components move apart.
Our method animates 3D-generated assets~\cite{xiang2026native,xu2026meshy} with single or multiple connected components $c_i$.
  }
  \label{fig:advanced_gen_cap}
\end{figure*}

\begin{table*}[t]
\small
\setlength\tabcolsep{4pt}
\centering
\ifdefined\tabL\else\newsavebox{\tabL}\newsavebox{\tabR}\newlength{\tabWL}\newlength{\tabWR}\fi
\sbox{\tabL}{%
\begin{tabular}{cccccccc}
\toprule
\multicolumn{1}{c}{\multirow{2}{*}[-0.5ex]{\textbf{Method}}} & \multirow{2}{*}[-0.5ex]{\textbf{Condition}} & \textbf{Alignment} & \multicolumn{3}{c}{\textbf{Geometry Fidelity}} & \multicolumn{2}{c}{\textbf{VLM Judge}} \\
\cmidrule(lr){3-3} \cmidrule(lr){4-6} \cmidrule(lr){7-8}
 & & \textbf{CLIP-T}$\uparrow$ & \textbf{DS}$\downarrow$ & \textbf{FVD}$\downarrow$ & \textbf{CD-3D}$\downarrow$ & \textbf{MQ}$\uparrow$ & \textbf{TA}$\uparrow$ \\
\midrule
AnimateAnyMesh~\cite{wu2025animateanymesh}     & 3D + Text      & 0.234 & 0.154 & 298.2 & 0.0906 & 6.0\%  & 6.4\%  \\
Motion 3-to-4 ${{\dagger}}$~\cite{chen2026motion}            & 3D + T2V$^{*}$ & 0.231 & 0.165 & 170.5 & 0.0924 & 10.4\% & 12.4\% \\
ActionMesh~\cite{sabathier2026actionmesh}      & 3D + T2V$^{*}$ & 0.234 & 0.162 & 153.9 & 0.0927 & 19.3\% & 21.3\% \\
BiMotion ${{\dagger}}$~\cite{wang2026bimotion}   & 3D + Text      & 0.235 & \textbf{0.144} & 195.9 & \textbf{0.0864} & 7.6\% & 7.6\% \\
UniMate ${{\dagger}}$~\cite{mou2026unimate}      & Rig + Text     & 0.236 & 0.151 & 199.3 & 0.0931 & 3.2\% & 4.0\% \\
\midrule
\textbf{Ours} & 3D + Text
& \cellcolor[HTML]{dae8fc}\textbf{0.236} & \cellcolor[HTML]{dae8fc}0.147 & \cellcolor[HTML]{dae8fc}\textbf{129.2} & \cellcolor[HTML]{dae8fc}0.0909
& \cellcolor[HTML]{dae8fc}\textbf{53.4\%} & \cellcolor[HTML]{dae8fc}\textbf{48.2\%} \\
\bottomrule
\end{tabular}}%
\sbox{\tabR}{%
\setlength\tabcolsep{1pt}%
\begin{tabular}{ccccc}
\toprule
\multicolumn{1}{c}{\multirow{2}{*}[-0.5ex]{\textbf{Method}}} & \multicolumn{4}{c}{\textbf{User Preference}} \\
\cmidrule(lr){2-5}
 & \textbf{SQ}$\uparrow$ & \textbf{MQ}$\uparrow$ & \textbf{MD}$\uparrow$ & \textbf{TA}$\uparrow$ \\
\midrule
AnimateAnyMesh~\cite{wu2025animateanymesh} & 0.2\% & 1.0\% & 1.4\% & 0.5\% \\
Motion 3-to-4~\cite{chen2026motion}        & 4.8\% & 6.5\% & 6.3\% & 6.3\% \\
ActionMesh~\cite{sabathier2026actionmesh}  & 3.9\% & 2.7\% & 5.3\% & 4.6\% \\
BiMotion~\cite{wang2026bimotion}           & 5.6\% & 3.1\% & 2.7\% & 2.4\% \\
UniMate~\cite{mou2026unimate}              & 3.6\% & 4.8\% & 4.3\% & 2.7\% \\
\midrule
\textbf{Ours} & \cellcolor[HTML]{dae8fc}\textbf{81.9\%} & \cellcolor[HTML]{dae8fc}\textbf{81.9\%} & \cellcolor[HTML]{dae8fc}\textbf{80.0\%} & \cellcolor[HTML]{dae8fc}\textbf{83.6\%} \\
\bottomrule
\end{tabular}}%
\setlength{\tabWL}{\dimexpr(0.97\textwidth)*\numexpr\wd\tabL\relax/\numexpr\wd\tabL+\wd\tabR\relax\relax}%
\setlength{\tabWR}{\dimexpr(0.97\textwidth)*\numexpr\wd\tabR\relax/\numexpr\wd\tabL+\wd\tabR\relax\relax}%
\begin{minipage}[t]{\tabWL}
\centering
\resizebox{\linewidth}{!}{\usebox{\tabL}}
\vspace{-5pt}
\caption{
\textbf{Zero-shot Comparison on ActionBench.}
$^{*}$ is driven by Wan2.2~\cite{wan2025wan} videos generated from text prompts, and training sets of ${{\dagger}}$ partially overlap with ActionBench.
}
\label{tab:zero_shot}
\end{minipage}%
\hfill
\begin{minipage}[t]{\tabWR}
\centering
\resizebox{\linewidth}{!}{\usebox{\tabR}}
\vspace{-5pt}
\caption{
\textbf{User Study.} $N{=}46$ from Prolific~\cite{palan2018prolific}.
}
\label{tab:user_study}
\end{minipage}

\bigskip 

\small
\setlength\tabcolsep{4pt}
\centering
\ifdefined\tabL\else\newsavebox{\tabL}\newsavebox{\tabR}\newlength{\tabWL}\newlength{\tabWR}\fi
\sbox{\tabL}{%
\begin{tabular}{cccccccccc}
\toprule
\multicolumn{1}{c}{\multirow{2}{*}[-0.5ex]{\textbf{Method}}} & \multicolumn{5}{c}{\textbf{Reconstruction}} & \multicolumn{4}{c}{\textbf{Generation}} \\
\cmidrule(lr){2-6} \cmidrule(lr){7-10}
 & \textbf{L1}$\downarrow$ & \textbf{DS}$\downarrow$ & \textbf{PSNR}$\uparrow$ & \textbf{LPIPS}$\downarrow$ & \textbf{Str.}$\downarrow$
 & \textbf{CLIP-T}$\uparrow$ & \textbf{DS}$\downarrow$ & \textbf{FVD}$\downarrow$ & \textbf{Str.}$\downarrow$ \\
\midrule
\textbf{Ours}
& \cellcolor[HTML]{dae8fc}\textbf{0.698} & \cellcolor[HTML]{dae8fc}\textbf{0.0088} & \cellcolor[HTML]{dae8fc}\textbf{35.85} & \cellcolor[HTML]{dae8fc}\textbf{0.0052} & \cellcolor[HTML]{dae8fc}\textbf{0.210}
& \cellcolor[HTML]{dae8fc}\textbf{0.2260} & \cellcolor[HTML]{dae8fc}0.1750 & \cellcolor[HTML]{dae8fc}124.3 & \cellcolor[HTML]{dae8fc}\textbf{0.362} \\
\textit{w/o} T-Voxels & 0.815 & 0.0145 & 34.47 & 0.0123 & 1.530 & 0.2258 & \textbf{0.1714} & \textbf{121.3} & 1.227 \\
\bottomrule
\end{tabular}}%
\sbox{\tabR}{%
\begin{tabular}{ccccc}
\toprule
\textbf{Method} & \textbf{L1}$\downarrow$ & \textbf{DS}$\downarrow$ & \textbf{LPIPS}$\downarrow$ & \textbf{Vel.~L1}$\downarrow$ \\
\midrule
\textbf{Ours} & \cellcolor[HTML]{dae8fc}\textbf{0.655} & \cellcolor[HTML]{dae8fc}\textbf{0.0087} & \cellcolor[HTML]{dae8fc}\textbf{0.0052} & \cellcolor[HTML]{dae8fc}\textbf{0.441} \\
\textit{w/o} mixer & 0.695 & 0.0092 & 0.0057 & 0.651 \\
\textit{w/o} multi-scale & 1.579 & 0.0174 & 0.0112 & 0.901 \\
\bottomrule
\end{tabular}}%
\setlength{\tabWL}{\dimexpr(0.97\textwidth)*\numexpr\wd\tabL\relax/\numexpr\wd\tabL+\wd\tabR\relax\relax}%
\setlength{\tabWR}{\dimexpr(0.97\textwidth)*\numexpr\wd\tabR\relax/\numexpr\wd\tabL+\wd\tabR\relax\relax}%
\begin{minipage}[t]{\tabWL}
\centering
\resizebox{\linewidth}{!}{\usebox{\tabL}}
\vspace{-5pt}
\caption{
\textbf{Ablation on T-Voxels at $T{=}64$.} 
Here Str.\ measures the percentage of surface area stretched relative to the static mesh, revealing the degree of vertex sticking.
}
\label{tab:ablation_tvoxel}
\end{minipage}%
\hfill
\begin{minipage}[t]{\tabWR}
\centering
\resizebox{\linewidth}{!}{\usebox{\tabR}}
\vspace{-5pt}
\caption{
\textbf{Ablation on VAE at $T{=}64$.} 
Evaluated at temporal boundaries between latents.
}
\label{tab:ablation_vae}
\end{minipage}
\vspace{-5pt}
\end{table*}

\subsection{Qualitative Results}
\label{sec:qual_result}

Fig.~\ref{fig:main_comparisons} compares Horizon4D with existing methods.
Our method produces large whole body movements similar to the ground truth, and follows the key actions in the text prompts.
We preserve the original shape, while existing methods produce small motions, distortion, or vertex sticking.
Additional visualizations can be found in Appendix~\ref{app:add_vis}.

We then show additional visualizations in Fig.~\ref{fig:advanced_gen_cap}.
Without T-Voxels, touching connected components stick together and stretch the faces between them (first row).
With T-Voxels, this problem is resolved under the same text prompts (second row).
The static meshes above all come from our dataset, so we further test in-the-wild assets produced by image-to-3D generation models. For single-component assets generated by~\cite{xiang2026native}, our method still generates natural motions (third row). For assets natively generated with multiple connected components by~\cite{xu2026meshy}, T-Voxels take full effect and enable motions that are complex in both time and space (fourth row).
These results show that our method generalizes well to in-the-wild static assets.

\subsection{Ablation Studies}
\label{sec:abaltion_studies}

We ablate our key designs in Tab.~\ref{tab:ablation_tvoxel} and Tab.~\ref{tab:ablation_vae}.
Replacing T-Voxels with standard sparse voxels (\textit{w/o T-Voxels}) degrades all reconstruction metrics and severely increases Str. in both reconstruction and generation.
This demonstrates that T-Voxels effectively reduce vertex sticking.
The same effect can be seen in Fig.~\ref{fig:advanced_gen_cap} (top).
Without the multi-scale readout (\textit{w/o multi-scale}), the reconstruction error increases significantly, as it cannot capture the full movements.
Removing the inter-latent mixer (\textit{w/o mixer}) increases the velocity error at the boundaries between latents, making the motion less continuous.
Together, these designs ensure the effectiveness and reliability of our method.

\section{Conclusions}

We presented Horizon4D, which combines the T-Voxel representation, the T-Voxel VAE, and the T-Voxel Flow for text-driven 4D mesh generation.
T-Voxels create one token per connected component to avoid vertex sticking, and the T-Voxel VAE compresses motion in both space and time.
The T-Voxel Flow then generates coherent motions over long horizons from sequential text prompts.
We also curate Horizon-1600h, a 4D mesh dataset that exceeds existing ones in duration, diversity, and scale.
Experiments show that Horizon4D outperforms existing methods both quantitatively and qualitatively, is preferred in the user study, and generalizes well to 3D-generated assets.

\section*{LLM Usage Statement}

We used generative AI tools to assist with writing and improve the grammar, clarity, and consistency of the manuscript.
All AI-assisted text was reviewed and revised by the authors, who take full responsibility for the final content. 
The text captions of our dataset are generated by VLM from renderings of each clip.
The VLM judge in evaluation is used to select the best result among all methods.


{
    \small
    \bibliographystyle{ieeenat_fullname}
    \bibliography{main}
}
\clearpage
\appendix
\maketitlesupplementary

\noindent{\large\scshape Table of Contents}
\vspace{1em}

\SetEnumitemKey{tocsub}{label=\textendash, leftmargin=1.8em, itemsep=2pt, topsep=3pt, parsep=0pt}
{\small
\begin{itemize}[label=\textbullet, leftmargin=1em, itemsep=3pt, parsep=0pt]
    \item \textsc{Related Work} \dotfill \ref{app:related_work}

    \item \textsc{Experimental Results} \dotfill \ref{app:add_exp_results}
    \begin{itemize}[tocsub]
        \item \textsc{Ablation on Data Scale} \dotfill \ref{app:ablation_data_scale}
        \item \textsc{Ablation on 3D-Generated Static Assets} \dotfill \ref{app:abl_gen_assets}
        \item \textsc{Longer Temporal 4D Mesh Generation} \dotfill \ref{app:long_gen}
        \item \textsc{Ablation on Tokens per Voxel} \dotfill \ref{app:abl_k}
        \item \textsc{Ablation on Multi-Scale Readout} \dotfill \ref{app:abl_multiscale}
        \item \textsc{Ablation on Static Mesh Orientation} \dotfill \ref{app:abl_yaw}
        \item \textsc{User Studies} \dotfill \ref{app:user_studies}
    \end{itemize}

    \item \textsc{Evaluation Details} \dotfill \ref{app:eval_details}
    \begin{itemize}[tocsub]
        \item \textsc{Evaluation Metrics} \dotfill \ref{app:eval_metrics}
        \item \textsc{VBench Metrics Analysis} \dotfill \ref{app:vbench}
    \end{itemize}

    \item \textsc{Additional Visualizations} \dotfill \ref{app:add_vis}

    \item \textsc{Dataset Details} \dotfill \ref{app:dataset_details}
    \begin{itemize}[tocsub]
        \item \textsc{Dataset Collection} \dotfill \ref{app:dataset_collection}
        \item \textsc{Dataset Preprocessing} \dotfill \ref{app:dataset_preprocessing}
        \item \textsc{Text Annotation} \dotfill \ref{app:text_annotation}
        \item \textsc{Dataset Statistics} \dotfill \ref{app:dataset_statistics}
        \item \textsc{Dataset Augmentation} \dotfill \ref{app:dataset_augmentation}
    \end{itemize}

    \item \textsc{Implementation Details} \dotfill \ref{app:implementation_details}
    \begin{itemize}[tocsub]
        \item \textsc{T-Voxel Representation Details} \dotfill \ref{app:t_voxel_repr_details}
        \item \textsc{T-Voxel VAE Details} \dotfill \ref{app:t_voxel_vae_details}
        \item \textsc{T-Voxel Flow Details} \dotfill \ref{app:t_voxel_flow_details}
        \item \textsc{Experimental Settings} \dotfill \ref{app:exp_set}
    \end{itemize}

    \item \textsc{Limitations \& Future Work} \dotfill \ref{app:limit_and_future}
\end{itemize}
}

\section{Related Work}
\label{app:related_work}

\textbf{4D Mesh Representations.} 
4D generation~\cite{miao2025advances,zhao2026advances} relies on an intermediate representation, since raw vertex trajectories are high-dimensional and redundant.
Optimization-based methods distill image and video diffusion models into dynamic NeRFs or Gaussians~\cite{singer2023text,bahmani20244d,ling2024align,jiang2024consistent4d,zeng2024stag4d,wu2024sc4d,ren2023dreamgaussian4d}.
Feed-forward methods generate videos across views and time~\cite{liang2024diffusion4d,jiang2024animate3d,zhang20244diffusion,xie2025sv4d,yao2025sv4d,wu2025cat4d,man2026turbo4dgen,wang20254real,zhao2025genxd,liu2025free4d,chen20254dnex} or a sequence of Gaussians or shapes~\cite{ren2024l4gm,li2025ss4d,zhang2025gaussian,chen2026ditex4d,yenphraphai2026helix4d,yenphraphai2026shapegen4d,gong2025swit,yin2026sculpt4d}.
Most of these outputs are Gaussians or per-frame shapes without consistent topology.
Rig-based methods predict skeletons and skinning weights~\cite{xu2020rignet,song2025magicarticulate,zhang2025one,liu2025riganything,deng2025anymate,zhang2026stable} or joints of articulated objects~\cite{li2026particulate,qiu2025articulate,zhou2026articraft}, and then generate skeletal motion~\cite{gat2025anytop,chen2025topology,song2026puppeteer,huang2025animax,mou2026unimate,zhang2026rigmo,feng2026skelgen4d,rempe2026kimodo}.
They keep the topology, but the motion is limited to a sparse set of bones.
Mesh animation methods instead deform the vertices of a mesh with fixed topology, driven by text~\cite{wu2025animateanymesh,wu2026animateanymesh++,wang2026bimotion,dai2025textmesh4d,t2mo2026} or videos~\cite{chen2026motion,sabathier2026actionmesh,jiang2026mesh4d,chen2025v2m4,shi2025drive,wu2026r,uzolas2025motiondreamer,li2024dreammesh4d}.
Related representations include latent vector sets for non-rigid tracking~\cite{cao2024motion2vecsets} and temporal Jacobians for motion transfer~\cite{muralikrishnan2024temporal}.
Most feed-forward ones encode motion at positions sampled from the surface, so touching surfaces at nearly the same position cannot be reliably assigned different motions.
Recent work~\cite{wu2026animateanymesh++} injects mesh connectivity into attention as a soft bias, which does not guarantee separation.
Instead, our T-Voxel representation creates one token per connected component in each voxel, which separates touching surfaces by construction.
Such components are not limited to artist-made assets, as recent 3D generators output an asset as multiple separate components~\cite{chen2025partgen,lin2026partcrafter,yang2026holopart,yan2025x,tang2026efficient,xu2026meshy}, supported by large annotated datasets~\cite{wang2026partnext}.
In this way, our representation preserves topology, supports spatially complex motions, and avoids vertex sticking on both artist-made and generated assets.

\textbf{4D Mesh Space-Time Latent Compression.} 
Latent generative models compress data with an autoencoder and generate in the latent space with diffusion or flow matching~\cite{lipman2022flow}.
For 3D shapes, the latent can be a vector set~\cite{zhang20233dshape2vecset,zhang2024clay,li2025triposg,zhao2025hunyuan3d,jia2025ultrashape}, a triplane~\cite{wu2024direct3d}, or a sparse voxel grid~\cite{ren2024xcube,xiang2025structured,xiang2026native,long2026lato,he2025sparseflex,li2026sparc3d,chen2026ultra3d}.
Sparse voxel latents scale to high resolutions, and several works extend them to 4D~\cite{li2025ss4d,yenphraphai2026helix4d,chen2026ditex4d,zhang2025gaussian}, but decode Gaussians or per-frame meshes.
Among mesh animation methods, some keep a separate latent for every frame~\cite{chen2026motion,sabathier2026actionmesh,mou2026unimate}, which compresses space only.
Others collapse a whole sequence into a single temporal token over a fixed number of surface tokens~\cite{wu2025animateanymesh,wang2026bimotion}, or encode time chunk by chunk~\cite{wu2026animateanymesh++}.
None of these latents scales with both mesh density and sequence length.
Video autoencoders compress space and time jointly~\cite{yang2025cogvideox,kong2024hunyuanvideo,wan2025wan}, but on dense pixel grids.
Instead, our T-Voxel VAE brings joint compression to sparse voxels with consistent topology, downsampling space by $16\times$ and folding the frames of each segment into channels.

\textbf{Data Scale and Long Sequence 4D Generation.} 
Existing 4D mesh datasets~\cite{liang2024diffusion4d,wu2025animateanymesh,chen2026motion,wang2026bimotion,mou2026unimate,sabathier2026actionmesh} are filtered from Objaverse~\cite{deitke2023objaverse}, and TexVerse~\cite{zhang2025texverse} collects animated assets from Sketchfab.
Rigging and articulation datasets~\cite{song2025magicarticulate,zhang2025one,deng2025anymate,iliash2026artiverse} focus on skeleton and joint annotations.
In human motion, scaling data from tens to thousands of hours has greatly improved text-driven generation~\cite{guo2022generating,tevet2022human,fan2025go,wen2025hy}.
Horizon-1600h brings this scale to general 4D meshes and adds tracked meshes and connected components.
For long sequences, text-driven mesh animation methods continue from the last frame of the previous clip~\cite{wu2025animateanymesh,wang2026bimotion,mou2026unimate}, which drops earlier context, and CompletionAny4D~\cite{nishizawa2026feed} fills in motion between keyframes.
Human motion methods compose actions from sequential text prompts~\cite{athanasiou2022teach,shafir2024human,zhao2025dartcontrol}, and video models generate frames conditioned on previously generated ones~\cite{chen2024diffusion,yin2025slow,huang2026self,zhang2026frame,cui2026self,liu2026rolling}.
Following this direction, our T-Voxel Flow generates window by window on mesh latents, where each window is conditioned on the last latent of the previous one and can take its own text prompt.

\begin{table*}[t]
\centering
\small
\begin{minipage}[c]{0.485\textwidth}
\centering
\setlength\tabcolsep{4.78pt}
\resizebox{\linewidth}{!}{%
\begin{tabular}{cccccccc}
\toprule
\multicolumn{1}{c}{\multirow{2}{*}[-0.5ex]{\textbf{Method}}} & \multirow{2}{*}[-0.5ex]{\textbf{Train Data}} & \multicolumn{2}{c}{\textbf{\textit{T} = 16}} & \multicolumn{2}{c}{\textbf{\textit{T} = 64}} & \multicolumn{2}{c}{\textbf{\textit{T} = 256}} \\
\cmidrule(lr){3-4} \cmidrule(lr){5-6} \cmidrule(lr){7-8}
 & & \textbf{L1}$\downarrow$ & \textbf{DS}$\downarrow$ & \textbf{L1}$\downarrow$ & \textbf{DS}$\downarrow$ & \textbf{L1}$\downarrow$ & \textbf{DS}$\downarrow$ \\
\midrule
AnimateAnyMesh & DyMesh & 1.15 & 0.013 & 4.87 & 0.037 & 21.30 & 0.098 \\
BiMotion (0.5K)    & BIMO   & 3.61 & 0.036 & 5.66 & 0.046 & 19.66 & 0.094 \\
BiMotion (1K)      & BIMO   & 3.31 & 0.031 & 5.37 & 0.041 & 19.45 & 0.090 \\
\midrule
Ours$^{\S}$ & BIMO & 1.09 & 0.012 & 1.00 & 0.012 & 1.12 & 0.017 \\
Ours & Ours
& \cellcolor[HTML]{dae8fc}\textbf{0.72} & \cellcolor[HTML]{dae8fc}\textbf{0.009}
& \cellcolor[HTML]{dae8fc}\textbf{0.70} & \cellcolor[HTML]{dae8fc}\textbf{0.009}
& \cellcolor[HTML]{dae8fc}\textbf{0.77} & \cellcolor[HTML]{dae8fc}\textbf{0.011} \\
\bottomrule
\end{tabular}
}
\end{minipage}
\hfill
\begin{minipage}[c]{0.485\textwidth}
\centering
\setlength\tabcolsep{2pt}
\resizebox{\linewidth}{!}{%
\begin{tabular}{cccccccc}
\toprule
\multicolumn{1}{c}{\multirow{2}{*}[-0.5ex]{\textbf{Method}}} & \multirow{2}{*}[-0.5ex]{\textbf{Train Data}} & \multicolumn{3}{c}{\textbf{\textit{T} = 64}} & \multicolumn{3}{c}{\textbf{\textit{T} = 256}} \\
\cmidrule(lr){3-5} \cmidrule(lr){6-8}
 & & \textbf{CLIP-T}$\uparrow$ & \textbf{DS}$\downarrow$ & \textbf{FVD}$\downarrow$ & \textbf{CLIP-T}$\uparrow$ & \textbf{DS}$\downarrow$ & \textbf{FVD}$\downarrow$ \\
\midrule
AnimateAnyMesh & DyMesh    & 0.221 & 0.234 & 476.3 & 0.223 & 0.238 & 285.1 \\
Motion 3-to-4        & Motion324 & 0.219 & 0.229 & 232.4 & 0.207 & 0.283 & 156.9 \\
ActionMesh  & Objaverse & 0.223 & 0.235 & 223.4 & 0.213 & 0.274 & 137.6 \\
BiMotion           & BIMO      & 0.220 & 0.227 & 388.2 & 0.224 & 0.228 & 230.6 \\
UniMate              & UniML3D   & 0.223 & 0.221 & 282.2 & 0.222 & 0.230 & 176.4 \\
\midrule
Ours$^{\S}$ & BIMO & 0.225 & 0.204 & 156.6 & \textbf{0.226} & 0.212 & 113.2 \\
Ours & Ours
& \cellcolor[HTML]{dae8fc}\textbf{0.226} & \cellcolor[HTML]{dae8fc}\textbf{0.175} & \cellcolor[HTML]{dae8fc}\textbf{124.3}
& \cellcolor[HTML]{dae8fc}0.224 & \cellcolor[HTML]{dae8fc}\textbf{0.189} & \cellcolor[HTML]{dae8fc}\textbf{63.4} \\
\bottomrule
\end{tabular}
}
\end{minipage}

\begin{minipage}[t]{0.485\textwidth}
\vspace{8pt}
\caption{
\textbf{Ablation on Data Scale for VAE Reconstruction.}
All methods are evaluated on our test set, and $^{\S}$ is zero-shot.
}
\label{tab:ablation_vae_bimo}
\end{minipage}
\hfill
\begin{minipage}[t]{0.485\textwidth}
\vspace{8pt}
\caption{
\textbf{Ablation on Data Scale for 4D Mesh Generation.}
All methods are evaluated on our test set, and $^{\S}$ is zero-shot.
}
\label{tab:ablation_gen_bimo}
\end{minipage}

\vspace{0pt}
\begin{minipage}[c]{0.485\textwidth}
\centering
\setlength\tabcolsep{3.18pt}
\resizebox{\linewidth}{!}{%
\begin{tabular}{ccccccc}
\toprule
\multicolumn{1}{c}{\multirow{2}{*}[-0.5ex]{\textbf{Method}}} & \multicolumn{3}{c}{\textbf{\textit{T} = 64}} & \multicolumn{3}{c}{\textbf{\textit{T} = 256}} \\
\cmidrule(lr){2-4} \cmidrule(lr){5-7}
 & \textbf{CLIP-T}$\uparrow$ & \textbf{MQ}$\uparrow$ & \textbf{TA}$\uparrow$ & \textbf{CLIP-T}$\uparrow$ & \textbf{MQ}$\uparrow$ & \textbf{TA}$\uparrow$ \\
\midrule
AnimateAnyMesh~\cite{wu2025animateanymesh}        & 0.221 & 4.7\%  & 5.7\%  & 0.221 & 18.3\% & 15.7\% \\
Motion 3-to-4$^{*}$~\cite{chen2026motion}         & 0.218 & 15.0\% & 18.3\% & 0.205 & 4.0\%  & 4.3\%  \\
ActionMesh$^{*}$~\cite{sabathier2026actionmesh}   & 0.222 & 31.0\% & 21.0\% & 0.210 & 9.3\%  & 10.3\% \\
BiMotion~\cite{wang2026bimotion}                  & 0.220 & 10.0\% & 8.0\%  & 0.221 & 18.3\% & 13.7\% \\
\midrule
\textbf{Ours}
& \cellcolor[HTML]{dae8fc}\textbf{0.222} & \cellcolor[HTML]{dae8fc}\textbf{39.3\%} & \cellcolor[HTML]{dae8fc}\textbf{47.0\%}
& \cellcolor[HTML]{dae8fc}\textbf{0.222} & \cellcolor[HTML]{dae8fc}\textbf{50.0\%} & \cellcolor[HTML]{dae8fc}\textbf{56.0\%} \\
\bottomrule
\end{tabular}
}
\end{minipage}
\hfill
\begin{minipage}[c]{0.485\textwidth}
\centering
\setlength\tabcolsep{3.18pt}
\resizebox{\linewidth}{!}{%
\begin{tabular}{ccccccc}
\toprule
\multicolumn{1}{c}{\multirow{2}{*}[-0.5ex]{\textbf{Method}}} & \multicolumn{3}{c}{\textbf{\textit{T} = 1024}} & \multicolumn{3}{c}{\textbf{\textit{T} = 3600}} \\
\cmidrule(lr){2-4} \cmidrule(lr){5-7}
 & \textbf{CLIP-T}$\uparrow$ & \textbf{MQ}$\uparrow$ & \textbf{TA}$\uparrow$ & \textbf{CLIP-T}$\uparrow$ & \textbf{MQ}$\uparrow$ & \textbf{TA}$\uparrow$ \\
\midrule
AnimateAnyMesh~\cite{wu2025animateanymesh} & 0.212 & 17.6\% & 16.7\% & 0.195 & 9.8\%  & 10.7\% \\
BiMotion~\cite{wang2026bimotion}           & 0.218 & 19.8\% & 19.9\% & 0.212 & 11.6\% & 12.9\% \\
UniMate~\cite{mou2026unimate}              & 0.215 & 18.9\% & 22.0\% & 0.210 & 10.2\% & 12.4\% \\
\midrule
\textbf{Ours}
& \cellcolor[HTML]{dae8fc}\textbf{0.222} & \cellcolor[HTML]{dae8fc}\textbf{43.8\%} & \cellcolor[HTML]{dae8fc}\textbf{41.4\%}
& \cellcolor[HTML]{dae8fc}\textbf{0.222} & \cellcolor[HTML]{dae8fc}\textbf{68.4\%} & \cellcolor[HTML]{dae8fc}\textbf{64.0\%} \\
\bottomrule
\end{tabular}
}
\end{minipage}

\begin{minipage}[t]{0.485\textwidth}
\vspace{8pt}
\caption{
\textbf{Ablation on 3D-Generated Static Assets.}
All static meshes are generated by~\cite{xu2026meshy}, and MQ and TA are VLM judge preferences (\%).
$^{*}$: driven by videos generated with Wan2.2~\cite{wan2025wan}.
}
\label{tab:abl_gen_assets}
\end{minipage}
\hfill
\begin{minipage}[t]{0.485\textwidth}
\vspace{8pt}
\caption{
\textbf{Longer Temporal 4D Mesh Generation.} Not that many ground truth sequences are as long as $T{=}1024$ or $T{=}3600$, so we prepare sequential text prompts for evaluation.
}
\label{tab:long_gen}
\end{minipage}
\vspace{-10pt}
\end{table*}

\section{Experimental Results}
\label{app:add_exp_results}

This section provides additional ablations, longer generation results, and details of the user studies.
\subsection{Ablation on Data Scale}
\label{app:ablation_data_scale}

We examine whether Horizon4D remains effective when it is trained on an existing dataset in place of Horizon-1600h.
With the same architecture and training settings, we train the T-Voxel VAE and the T-Voxel Flow only on BIMO~\cite{wang2026bimotion}, the dataset used by BiMotion, and evaluate them on our test set.
This variant, marked with ${\S}$, never sees our data during training.
Tab.~\ref{tab:ablation_vae_bimo} reports the VAE reconstruction results, where this variant still achieves a clearly lower error than existing methods, and its error stays stable as the sequence becomes longer.
Tab.~\ref{tab:ablation_gen_bimo} reports the 4D mesh generation results, where it also outperforms all existing methods at both lengths.
This indicates that the T-Voxel latents are effective regardless of the training data.
Training on Horizon-1600h further reduces the reconstruction error and improves the geometry fidelity of the generated results.
These results show the effectiveness of both our method and our dataset.

\subsection{Ablation on 3D-Generated Static Assets}
\label{app:abl_gen_assets}

We then examine whether Horizon4D generalizes to static meshes produced by 3D generators, whose topology and connected components differ from those of the artist-made meshes in Horizon-1600h.
Specifically, we generate the static meshes with~\cite{xu2026meshy} and animate them with all methods.
UniMate is not included because it requires a rig as input, which generated assets do not provide.
Tab.~\ref{tab:abl_gen_assets} reports the generation results on these assets, where Horizon4D outperforms all existing methods at both lengths.
This indicates that the T-Voxel Flow, although trained only on Horizon-1600h, transfers to assets from a different source, which is consistent with the visual results in Fig.~\ref{fig:advanced_gen_cap}.
They show that Horizon4D can directly animate 3D-generated assets.

\subsection{Longer Temporal 4D Mesh Generation}
\label{app:long_gen}

Horizon4D is designed for long sequences, so we evaluate it at lengths far beyond those in the main experiments.
Specifically, we generate sequences of $T{=}1024$ and $T{=}3600$ frames window by window as described in Sec.~\ref{app:t_voxel_flow_details}, where the latter lasts two minutes.
Since not many ground-truth sequences are this long, we prepare a sequence of text prompts for each static mesh, one for each window.
Existing methods reach these lengths by chaining multiple runs.
Tab.~\ref{tab:long_gen} reports the generation results at both lengths, where Horizon4D outperforms all existing methods, and its advantage becomes larger at the longer length.
This indicates that the T-Voxel Flow stays stable over long horizons, while existing methods degrade as the sequence becomes longer.
They indicate that Horizon4D scales to long 4D mesh generation.

\subsection{Ablation on Tokens per Voxel}
\label{app:abl_k}

The number of tokens per voxel $K$ decides how many connected components can be kept separate inside one voxel.
To study its effect, we build the T-Voxels of the test set with different values of $K$ and evaluate the same T-Voxel VAE on them, where $K{=}1$ corresponds to the setting without T-Voxels.
Tab.~\ref{tab:abl_k} reports the reconstruction results at three lengths, where $K{=}1$ is clearly the worst and produces by far the most stretched surface, since the connected components in a voxel are forced to share one token.
The results improve quickly as $K$ increases and saturate around our setting $K{=}8$, and larger values bring almost no further gain.
These results demonstrate the effectiveness of T-Voxels and support our choice of $K$.

\begin{table*}[t]
\small
\setlength\tabcolsep{3pt}
\centering
\begin{tabular}{cccccccccccccccc}
\toprule
\multirow{2}{*}[-0.5ex]{\boldmath$K$} & \multicolumn{5}{c}{\textbf{\textit{T} = 16}} & \multicolumn{5}{c}{\textbf{\textit{T} = 64}} & \multicolumn{5}{c}{\textbf{\textit{T} = 256}} \\
\cmidrule(lr){2-6} \cmidrule(lr){7-11} \cmidrule(lr){12-16}
 & \textbf{L1}$\downarrow$ & \textbf{DS}$\downarrow$ & \textbf{PSNR}$\uparrow$ & \textbf{LPIPS}$\downarrow$ & \textbf{Str.}$\downarrow$
 & \textbf{L1}$\downarrow$ & \textbf{DS}$\downarrow$ & \textbf{PSNR}$\uparrow$ & \textbf{LPIPS}$\downarrow$ & \textbf{Str.}$\downarrow$
 & \textbf{L1}$\downarrow$ & \textbf{DS}$\downarrow$ & \textbf{PSNR}$\uparrow$ & \textbf{LPIPS}$\downarrow$ & \textbf{Str.}$\downarrow$ \\
\midrule
1        & 0.875 & 0.0140 & 34.17 & 0.0123 & 1.422 & 0.815 & 0.0145 & 34.47 & 0.0123 & 1.530 & 0.868 & 0.0172 & 33.37 & 0.0158 & 2.144 \\
2        & 0.749 & 0.0114 & 35.03 & 0.0081 & 0.279 & 0.730 & 0.0114 & 35.20 & 0.0083 & 0.251 & 0.790 & 0.0143 & 34.53 & 0.0115 & 0.906 \\
4        & 0.722 & 0.0087 & 35.55 & 0.0052 & 0.217 & 0.701 & 0.0089 & 35.69 & 0.0055 & 0.210 & 0.767 & 0.0107 & 34.97 & 0.0077 & 0.461 \\
6        & 0.721 & 0.0086 & \textbf{35.74} & \textbf{0.0049} & 0.218 & 0.699 & 0.0088 & 35.82 & 0.0052 & 0.211 & 0.765 & 0.0107 & 34.97 & 0.0077 & 0.460 \\
\rowcolor[HTML]{dae8fc}
8        & 0.720 & \textbf{0.0086} & 35.71 & 0.0050 & 0.216 & 0.698 & \textbf{0.0088} & 35.85 & \textbf{0.0052} & 0.210 & \textbf{0.765} & \textbf{0.0107} & \textbf{35.04} & \textbf{0.0076} & \textbf{0.460} \\
10       & \textbf{0.719} & 0.0086 & 35.72 & 0.0050 & 0.214 & 0.698 & 0.0088 & \textbf{35.86} & 0.0052 & 0.209 & 0.765 & 0.0107 & 35.04 & 0.0076 & 0.460 \\
255      & \textbf{0.719} & 0.0086 & 35.72 & 0.0050 & \textbf{0.213} & \textbf{0.697} & 0.0088 & \textbf{35.86} & 0.0053 & \textbf{0.208} & 0.765 & 0.0107 & 35.04 & 0.0076 & 0.460 \\
\bottomrule
\end{tabular}
\vspace{-5pt}
\caption{
\textbf{Ablation on the Tokens per Voxel $K$.}
Here $K{=}1$ corresponds to \textit{w/o} T-Voxels, and our setting $K{=}8$ is highlighted.
}
\label{tab:abl_k}

\bigskip

\small
\setlength\tabcolsep{2.6pt}
\centering
\begin{tabular}{ccccccccccccccccc}
\toprule
\multicolumn{5}{c}{\textbf{Readout Scales}} & \multicolumn{4}{c}{$\boldsymbol{T}$ \textbf{= 16}} & \multicolumn{4}{c}{$\boldsymbol{T}$ \textbf{= 64}} & \multicolumn{4}{c}{$\boldsymbol{T}$ \textbf{= 256}} \\
\cmidrule(lr){1-5} \cmidrule(lr){6-9} \cmidrule(lr){10-13} \cmidrule(lr){14-17}
$\boldsymbol{32^3}$ & $\boldsymbol{64^3}$ & $\boldsymbol{128^3}$ & $\boldsymbol{256^3}$ & $\boldsymbol{512^3}$
 & \textbf{L1}$\downarrow$ & \textbf{DS}$\downarrow$ & \textbf{PSNR}$\uparrow$ & \textbf{LPIPS}$\downarrow$
 & \textbf{L1}$\downarrow$ & \textbf{DS}$\downarrow$ & \textbf{PSNR}$\uparrow$ & \textbf{LPIPS}$\downarrow$
 & \textbf{L1}$\downarrow$ & \textbf{DS}$\downarrow$ & \textbf{PSNR}$\uparrow$ & \textbf{LPIPS}$\downarrow$ \\
\midrule
\checkmark &            &            &            &            & 1.658 & 0.0169 & 31.05 & 0.0110 & 1.694 & 0.0174 & 31.14 & 0.0111 & 1.875 & 0.0202 & 30.39 & 0.0140 \\
\checkmark & \checkmark &            &            &            & 0.912 & 0.0105 & 34.33 & 0.0063 & 0.941 & 0.0107 & 34.40 & 0.0065 & 1.040 & 0.0127 & 33.55 & 0.0089 \\
\checkmark & \checkmark & \checkmark &            &            & 0.765 & 0.0091 & 35.33 & 0.0053 & 0.787 & 0.0094 & 35.42 & 0.0056 & 0.859 & 0.0113 & 34.56 & 0.0080 \\
\checkmark & \checkmark & \checkmark & \checkmark &            & 0.725 & 0.0086 & 35.70 & 0.0050 & 0.708 & 0.0088 & 35.82 & 0.0053 & 0.775 & 0.0107 & 35.00 & 0.0076 \\
\checkmark & \checkmark & \checkmark & \checkmark & \checkmark
& \cellcolor[HTML]{dae8fc}\textbf{0.720} & \cellcolor[HTML]{dae8fc}\textbf{0.0086} & \cellcolor[HTML]{dae8fc}\textbf{35.71} & \cellcolor[HTML]{dae8fc}\textbf{0.0050}
& \cellcolor[HTML]{dae8fc}\textbf{0.698} & \cellcolor[HTML]{dae8fc}\textbf{0.0088} & \cellcolor[HTML]{dae8fc}\textbf{35.85} & \cellcolor[HTML]{dae8fc}\textbf{0.0052}
& \cellcolor[HTML]{dae8fc}\textbf{0.765} & \cellcolor[HTML]{dae8fc}\textbf{0.0107} & \cellcolor[HTML]{dae8fc}\textbf{35.04} & \cellcolor[HTML]{dae8fc}\textbf{0.0076} \\
\bottomrule
\end{tabular}
\vspace{-5pt}
\caption{
\textbf{Ablation on Multi-scale Readout.} 
Starting from the coarsest scale, each row adds a finer readout resolution to the VAE.
}
\label{tab:ablation_multiscale}
\vspace{-5pt}
\end{table*}

\subsection{Ablation on Multi-scale Readout}
\label{app:abl_multiscale}

The Multi-Scale Readout sums the displacements that are read out at $S$ resolutions, from coarse to fine (Eq.~\ref{eq:multiscale}).
To see what each resolution contributes, we start from the coarsest one and add the finer resolutions one by one.
Tab.~\ref{tab:ablation_multiscale} reports the reconstruction results of these settings at three lengths, where every added resolution improves the results, and the full setting is the best in all metrics.
The coarse resolutions bring the largest gains, and the gain becomes smaller toward the finest ones.
This indicates that most of a motion consists of large movements, which the coarse resolutions already represent well, while the fine resolutions refine the remaining surface details.
These results demonstrate that the resolutions are complementary and support the design of the Multi-Scale Readout.

\subsection{Ablation on Static Mesh Orientation}
\label{app:abl_yaw}

T-Voxels are built on an axis-aligned grid, so the VAE receives a different input when the same static mesh faces a different direction.
To see whether this affects the reconstruction, we rotate each static mesh in the test set together with its motion around the vertical axis by 90, 180, and 270 degrees.
Tab.~\ref{tab:abl_yaw} reports the reconstruction results under these orientations at three lengths, where the results stay close to those of the original orientation in all metrics.
This indicates that the rotation augmentation in Sec.~\ref{app:dataset_augmentation} makes the VAE robust to the orientation of the static mesh.
These results show that the VAE does not rely on a particular orientation of the static mesh.

\subsection{User Studies}
\label{app:user_studies}

\begin{figure}[t]
  \centering
  \resizebox{\columnwidth}{!}{%
  \includegraphics[height=10cm]{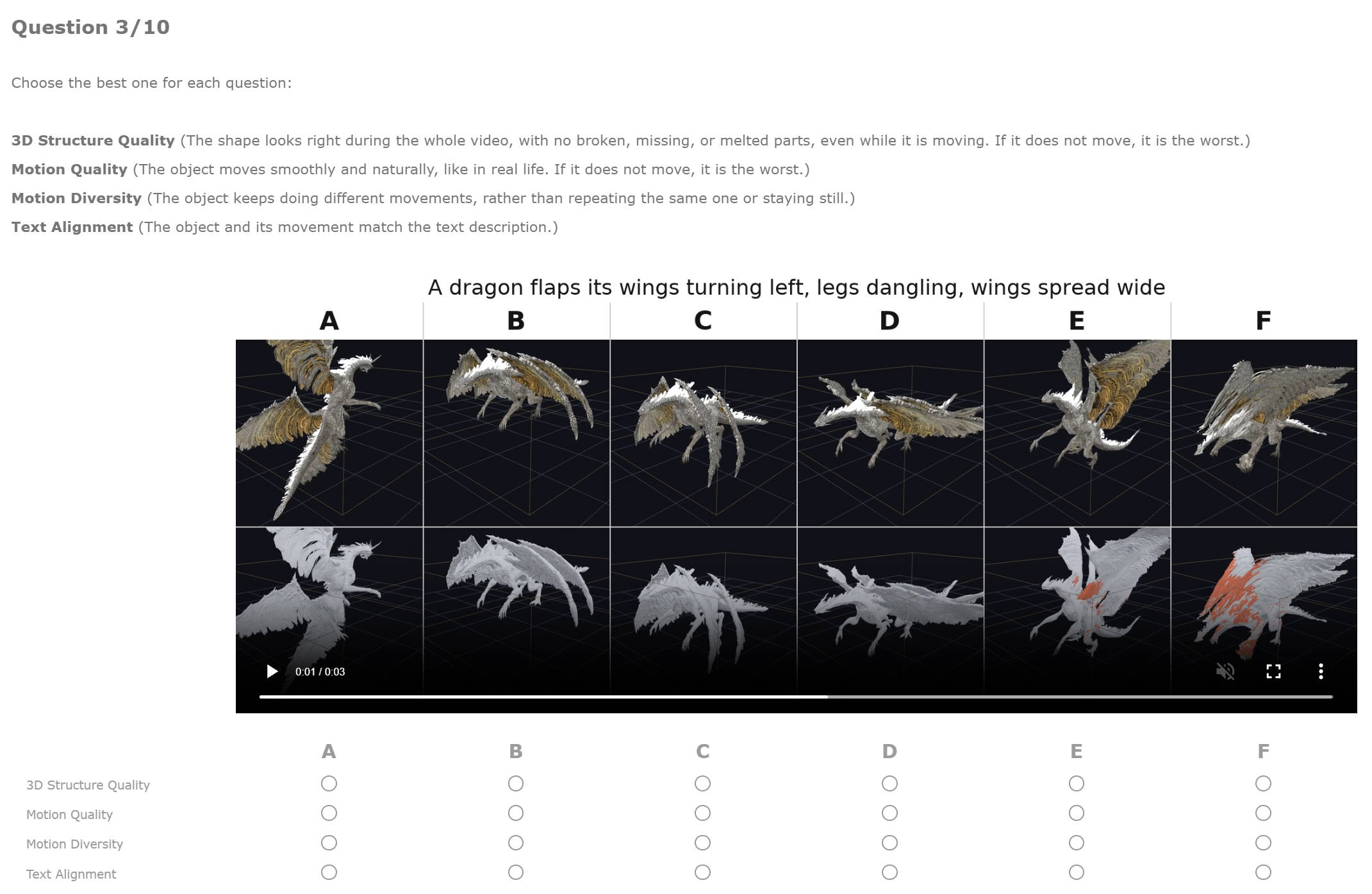}
  }
  \vspace{-10pt}
\caption{
\textbf{Interface of the User Study.}
Participants watch six anonymized results and choose the best one for each criterion.
}
  \label{fig:interface_of_user_studies}
  \vspace{-5pt}
\end{figure}

To complement the automatic metrics, we conduct a user study on Prolific~\cite{palan2018prolific} with 46 participants.
In each question, a participant watches a video that shows the text prompt and the results of six methods, i.e., the five existing methods and Horizon4D, which are anonymized and placed in a random order.
The participant then selects the best result for each of four criteria.
\textit{3D Structure Quality} asks whether the shape stays intact while it moves, \textit{Motion Quality} whether the motion is smooth and natural, \textit{Motion Diversity} whether the object keeps doing different movements, and \textit{Text Alignment} whether the motion matches the text prompt.
Fig.~\ref{fig:interface_of_user_studies} illustrates the interface, where the top row shows the textured results and the bottom row the untextured ones.
As shown in Tab.~\ref{tab:user_study}, participants prefer Horizon4D over all existing methods on all four criteria.
These results show that humans clearly perceive the improvements of Horizon4D.

\section{Evaluation Details}
\label{app:eval_details}

This section defines the evaluation metrics and analyzes the metrics on the 4D mesh generation task.

\subsection{Evaluation Metrics}
\label{app:eval_metrics}

\textbf{Reconstruction Metrics.}
L1 is the mean absolute error between the reconstructed and ground truth vertex positions, reported in $10^{-3}$ of the side length of the normalized cube.
Vel. L1 is the L1 error of the displacement between adjacent frames, which measures temporal continuity.
Str. is the percentage of surface area covered by stretched triangles, where a triangle is stretched if its longest edge is at least three times as long as in the static mesh.
The remaining metrics are computed on renderings from four views placed around the object at 90-degree steps, at a resolution of $512{\times}512$ and with the same cameras for the ground truth and all methods.
DS is the DreamSim~\cite{fu2023dreamsim} distance between each rendered frame and the ground-truth frame at the same time and view.
Following~\cite{xiang2026native}, PSNR and LPIPS are computed between the normal maps rendered from the reconstructed and ground truth meshes, which are sensitive to surface details.

\textbf{Generation Metrics.}
The generation metrics use the same renderings.
CLIP-T is the cosine similarity between the CLIP ViT-L/14~\cite{radford2021learning} embeddings of each rendered frame and the text prompt.
DS is computed in the same way as for reconstruction.
FVD~\cite{unterthiner2018towards} is the Fr\'echet distance between the I3D features of the rendered videos of a method and those of the ground truth.
CD-3D is the Chamfer distance between the generated and ground-truth meshes at each frame, computed with the evaluation code of ActionBench~\cite{sabathier2026actionmesh}.
MQ and TA come from a VLM judge, which is shown the text prompt and the results of all methods in an anonymized and random order, and selects the best one in terms of motion quality and text alignment.
Each sample is judged three times with different orders, and we report the percentage of selections that each method receives.

\subsection{VBench Metrics Analysis}
\label{app:vbench}

We also compute the VBench~\cite{huang2024vbench} metrics on the rendered videos of all methods, together with the ground truth, random animations, and static animations without any motion.
Tab.~\ref{tab:vbench_analysis} reports the results on our test set, where the static animations obtain the best scores in most metrics although they contain no motion.
Dynamic degree is the only metric that favors motion, but it only measures how much the object moves and not whether the motion is correct.
Moreover, the random animations, which are unrelated to either the static mesh or the text prompt, still obtain scores comparable to the ground truth.
These observations suggest that the VBench metrics alone may not fully reflect the quality of 4D mesh generation.
We therefore use other widely used metrics for the comparison in Tab.~\ref{tab:4d_gen_comparison}.

\begin{table}[t]
\small
\setlength\tabcolsep{1.5pt}
\centering
\resizebox{\columnwidth}{!}{%
\begin{tabular}{cccccccccc}
\toprule
\multirow{2}{*}[-0.5ex]{\textbf{Yaw}} & \multicolumn{3}{c}{\textbf{\textit{T} = 16}} & \multicolumn{3}{c}{\textbf{\textit{T} = 64}} & \multicolumn{3}{c}{\textbf{\textit{T} = 256}} \\
\cmidrule(lr){2-4} \cmidrule(lr){5-7} \cmidrule(lr){8-10}
 & \textbf{L1}$\downarrow$ & \textbf{DS}$\downarrow$ & \textbf{PSNR}$\uparrow$
 & \textbf{L1}$\downarrow$ & \textbf{DS}$\downarrow$ & \textbf{PSNR}$\uparrow$
 & \textbf{L1}$\downarrow$ & \textbf{DS}$\downarrow$ & \textbf{PSNR}$\uparrow$ \\
\midrule
\rowcolor[HTML]{dae8fc}
$0^\circ$   & \textbf{0.720} & \textbf{0.0086} & \textbf{35.71} & \textbf{0.698} & 0.0088 & \textbf{35.85} & \textbf{0.765} & 0.0107 & 35.04 \\
$90^\circ$  & 0.730 & 0.0091 & 35.69 & 0.699 & 0.0091 & 35.85 & 0.776 & 0.0110 & 34.94 \\
$180^\circ$ & 0.732 & 0.0087 & 35.61 & 0.699 & \textbf{0.0087} & 35.85 & 0.767 & \textbf{0.0098} & \textbf{35.22} \\
$270^\circ$ & 0.744 & 0.0102 & 35.48 & 0.712 & 0.0099 & 35.68 & 0.779 & 0.0119 & 34.83 \\
\bottomrule
\end{tabular}
}
\vspace{-5pt}
\caption{
\textbf{Ablation on Static Mesh Orientation.}
Yaw denotes the rotation of the static mesh around the vertical axis.
}
\label{tab:abl_yaw}

\bigskip

\small
\setlength\tabcolsep{3pt}
\centering
\resizebox{\columnwidth}{!}{%
\begin{tabular}{ccccccc}
\toprule
\multicolumn{1}{c}{\multirow{2}{*}[-0.5ex]{\textbf{Method}}} & \multicolumn{6}{c}{\textbf{VBench}} \\
\cmidrule(lr){2-7}
 & \textbf{OC}$\uparrow$ & \textbf{SC}$\uparrow$ & \textbf{TF}$\uparrow$ & \textbf{MS}$\uparrow$ & \textbf{DD}$\uparrow$ & \textbf{AQ}$\uparrow$ \\
\midrule
Ground Truth      & 0.192 & 0.893 & 0.987 & 0.988 & 0.375 & 0.448 \\
Random Animations & 0.186 & 0.892 & 0.985 & 0.986 & 0.458 & 0.456 \\
Static Animations & 0.178 & \textbf{1.000} & \textbf{1.000} & \textbf{0.996} & 0.000 & \textbf{0.464} \\
\midrule
AnimateAnyMesh~\cite{wu2025animateanymesh} & 0.187 & 0.947 & 0.992 & 0.993 & 0.072 & 0.463 \\
Motion 3-to-4$^{*}$~\cite{chen2026motion}        & 0.192 & 0.862 & 0.985 & 0.986 & 0.432 & 0.441 \\
ActionMesh$^{*}$~\cite{sabathier2026actionmesh}  & \textbf{0.197} & 0.861 & 0.985 & 0.987 & \textbf{0.482} & 0.452 \\
BiMotion~\cite{wang2026bimotion}           & 0.183 & 0.952 & 0.993 & 0.992 & 0.080 & 0.462 \\
UniMate~\cite{mou2026unimate}              & 0.189 & 0.930 & 0.988 & 0.990 & 0.205 & 0.464 \\
\midrule
\textbf{Ours} & \cellcolor[HTML]{dae8fc}0.195 & \cellcolor[HTML]{dae8fc}0.896 & \cellcolor[HTML]{dae8fc}0.986 & \cellcolor[HTML]{dae8fc}0.988 & \cellcolor[HTML]{dae8fc}0.365 & \cellcolor[HTML]{dae8fc}0.451 \\
\bottomrule
\end{tabular}
}
\vspace{-5pt}
\caption{
\textbf{VBench Prefers Static Animations.} Static animations achieve the best SC, TF, MS, and AQ despite no motion.
$^{*}$: driven by videos generated from the text prompts with Wan2.2~\cite{wan2025wan}.
}
\label{tab:vbench_analysis}
\vspace{-10pt}
\end{table}

\section{Additional Visualizations}
\label{app:add_vis}

\begin{figure*}[t]
  \centering
  \includegraphics[width=\textwidth]{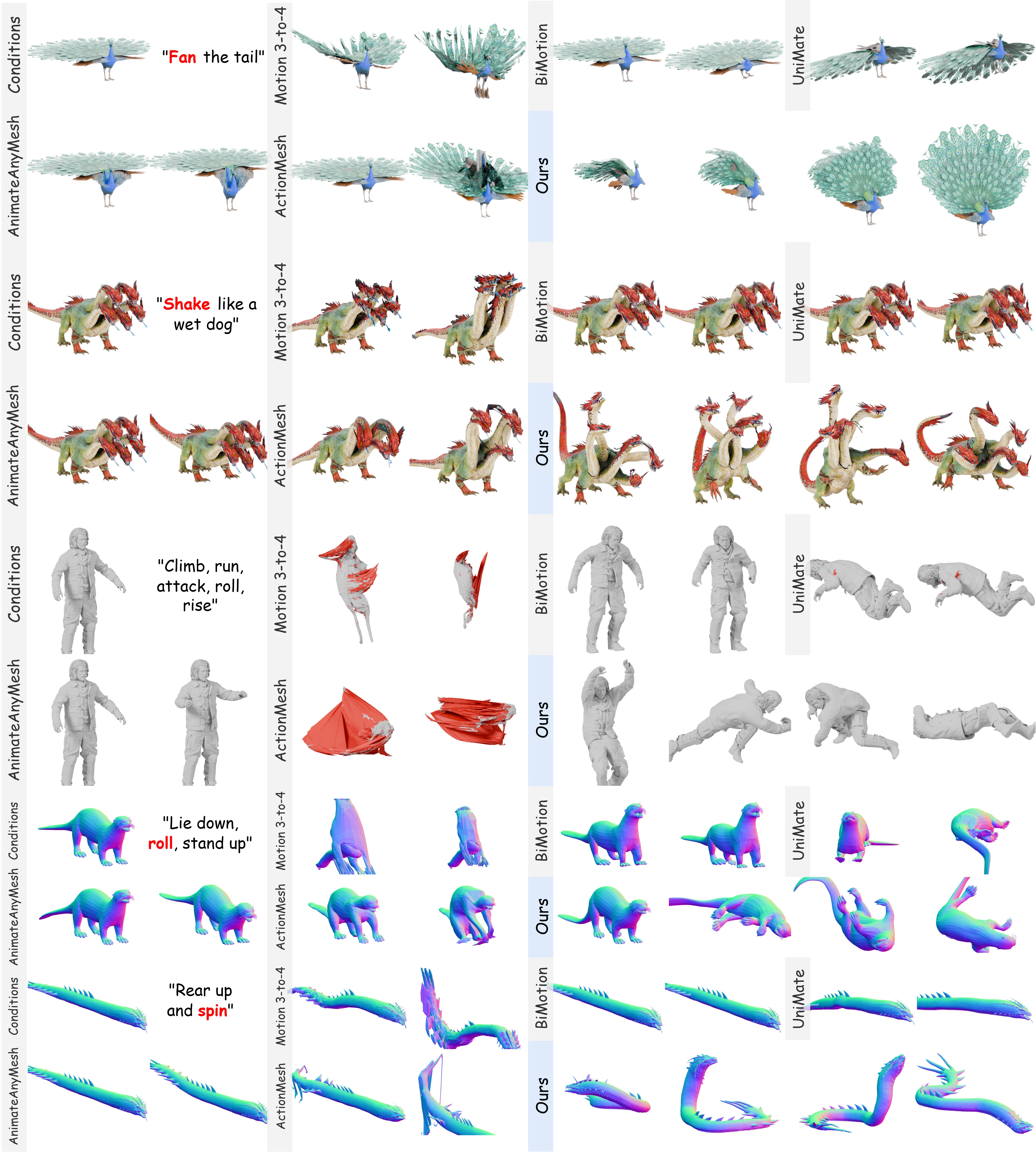}
  \vspace{-15pt}
  \caption{
\textbf{Additional Comparisons.} Existing methods show small motions, distortions, or stretched faces (red), unlike ours.
  }
  \label{fig:additional_compare}
\end{figure*}

Fig.~\ref{fig:additional_compare} provides additional qualitative comparisons of text-driven 4D mesh generation.
Given the same static mesh and text prompt, existing methods mostly produce small motions, and those that move more tend to distort the shape or stretch the faces.
In contrast, our approach follows the prompts with large motions while keeping the shape intact.
To better demonstrate our method, we provide more video and interactive demos in the supplementary material.

\section{Dataset Details}
\label{app:dataset_details}

This section describes how Horizon-1600h is collected, processed, annotated, and augmented, also with its statistics.

\subsection{Dataset Collection}
\label{app:dataset_collection}

Most existing 4D mesh datasets are collected from Objaverse~\cite{deitke2023objaverse} and Sketchfab.
Their assets are uploaded by individual users, and each object usually carries only a short animation, so these datasets stay within a few hundred hours.
In contrast, Horizon-1600h consists of production assets created by designers and artists, where each character comes with a full set of animations.
Such assets offer production quality at a large scale, which directly targets the quality that real applications require.
We keep the clips that drive the whole skeleton and remove very short, nearly static, and duplicated clips.
All clips are sampled at 30 frames per second, and their diversity is shown in Fig.~\ref{fig:dataset_stats}.

\subsection{Dataset Preprocessing}
\label{app:dataset_preprocessing}

We scale each object so that its rest pose fits in a unit cube, and all clips of the object share this scale.
The rest pose, which serves as the static mesh of the object, is then converted into T-Voxels as described in Sec.~\ref{sec:t_voxel_repr}.
Since T-Voxels depend only on the static mesh, this is done once per object and reused by all of its clips.
For each clip, we apply the animation to the rest pose through its skin weights and compute the per-frame displacement of every vertex, from which the trajectory of each token is obtained through its binding to the mesh.
Finally, each clip is cut into windows of 64 frames, which matches one window of T-Voxel Flow.

\subsection{Text Annotation}
\label{app:text_annotation}

\textbf{Image Prompts.}
For each window, we render nine frames spread over the window from four cameras placed around the object at 90-degree steps.
Each camera gives one sheet that arranges its nine frames in a $3{\times}3$ grid in temporal order, so that the VLM sees the whole motion in a single image.
Every frame is centered on the object, so its travel is not visible in the images and is provided to the VLM as measured values instead.
We also render a card that shows the middle frame from all four cameras.

\textbf{Captioning.}
The captions are generated by a VLM in three stages.
\textit{(1) Front.} Assets from different sources face different directions, so no fixed camera is guaranteed to see the front of an object.
Given the card, the VLM therefore selects the camera that faces the front, which determines the front, left, and right sheets.
With the front known, words such as forward, left, and right in a caption refer to the object itself rather than to the camera.
\textit{(2) Subject.} A single object appears in many windows, and naming it separately in each window would give the same object different names.
Given the three sheets, the VLM therefore names the object and describes its body layout once, and all windows of the object share this result.
The caption stage can then focus on the motion and refer to the limbs that the object actually has.
\textit{(3) Caption.} For each window, the VLM receives the three sheets, the subject, and the measured travel distance and turning angle, and writes a short caption of a few words and a precise caption of one or two sentences with the prompt in Fig.~\ref{fig:caption_prompt}.

\textbf{Text Embeddings.}
Each caption is then encoded by the frozen Qwen3-VL-Embedding-2B~\cite{qwen3vlembedding}.
We keep the embedding of every text token rather than a single pooled vector, so that the T-Voxel Flow can attend to individual words.
These embeddings are computed once and cached, and the text encoder is not run during training.

\subsection{Dataset Statistics}
\label{app:dataset_statistics}

\begin{figure*}[t]
  \centering
  \resizebox{\textwidth}{!}{%
  \setlength{\tabcolsep}{0pt}%
  \begin{tabular}{c@{\hspace{6pt}}c@{\hspace{6pt}}c}
    \includegraphics[height=4cm]{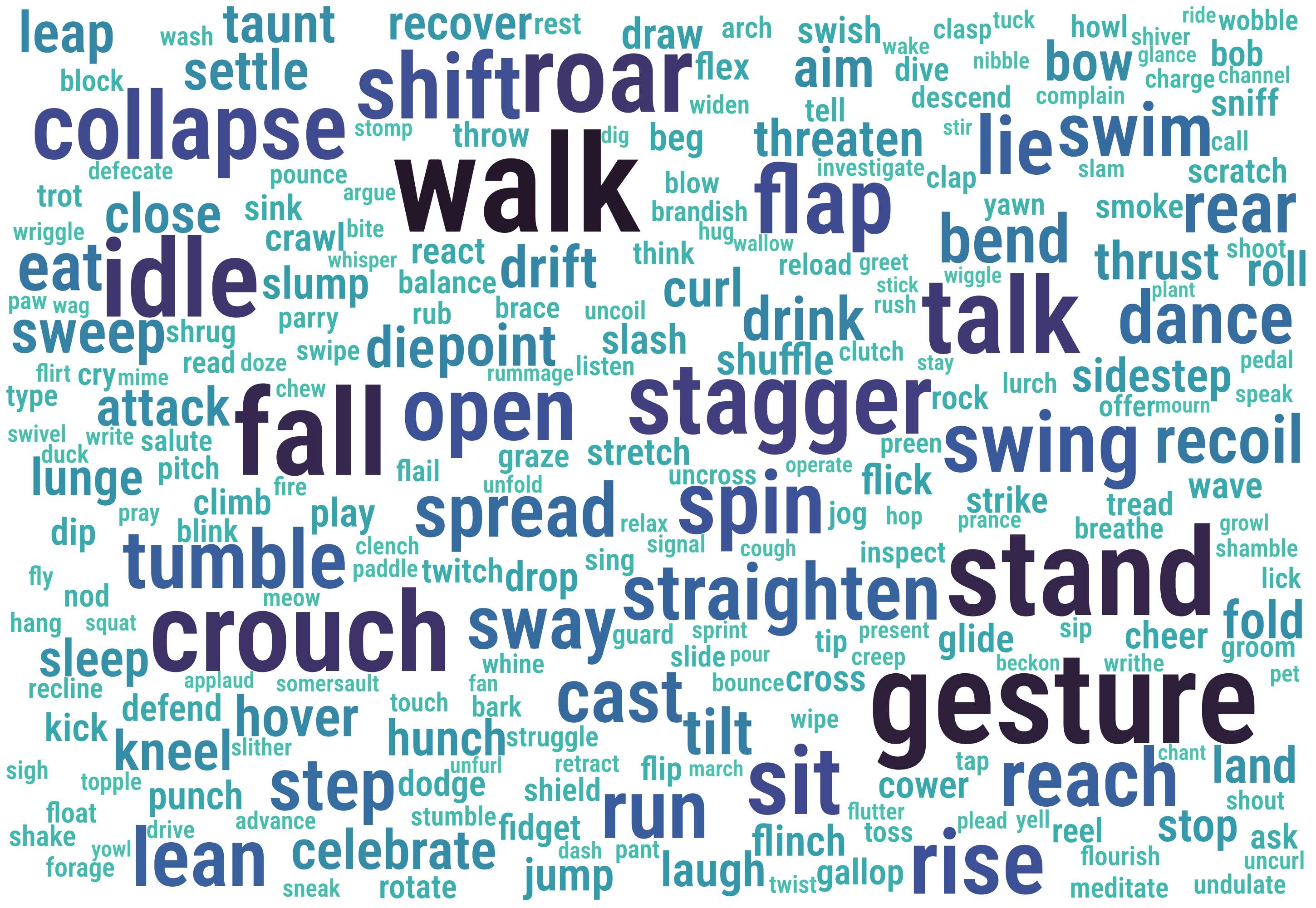} &
    \includegraphics[height=4cm]{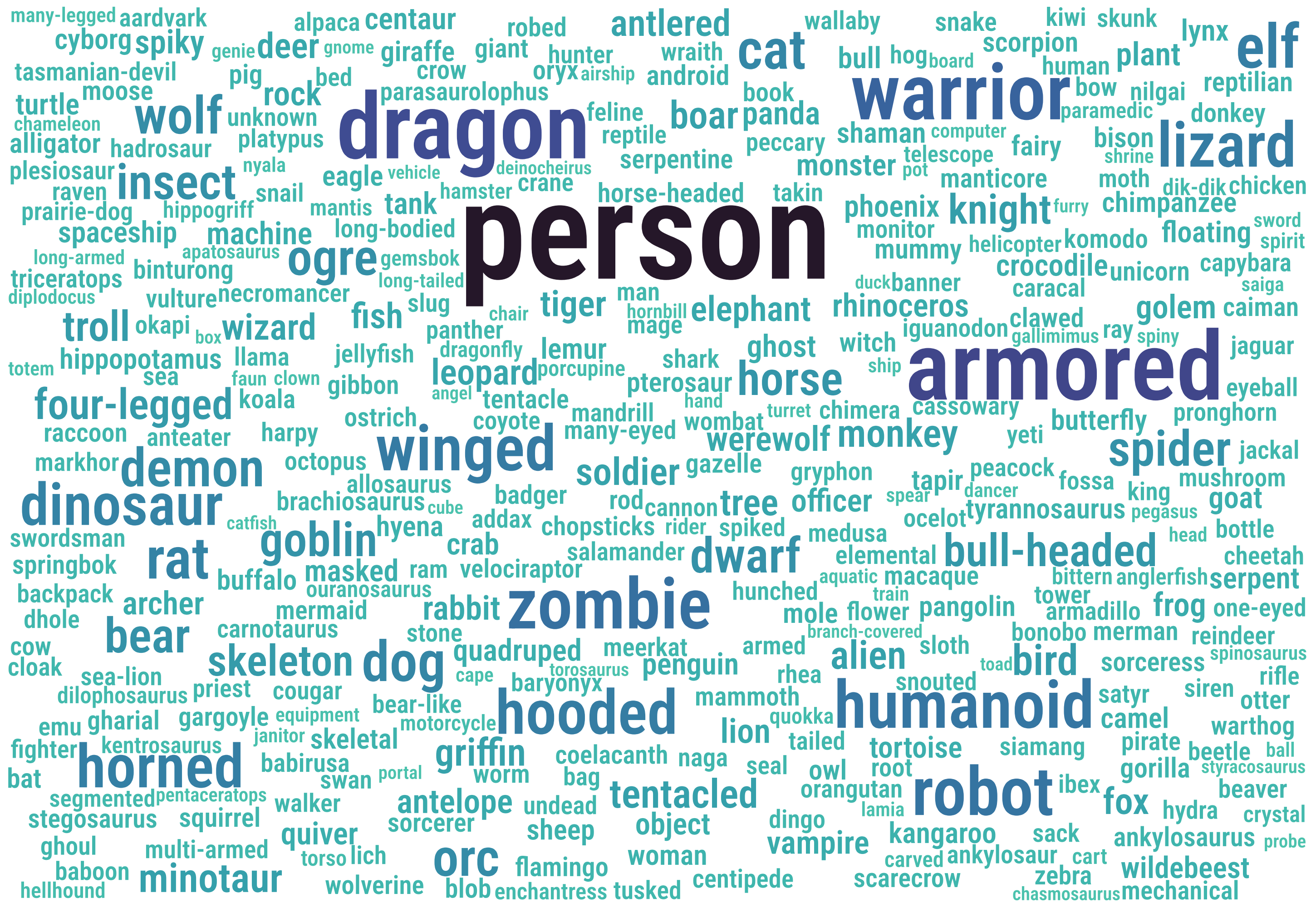} &
    \includegraphics[height=4cm]{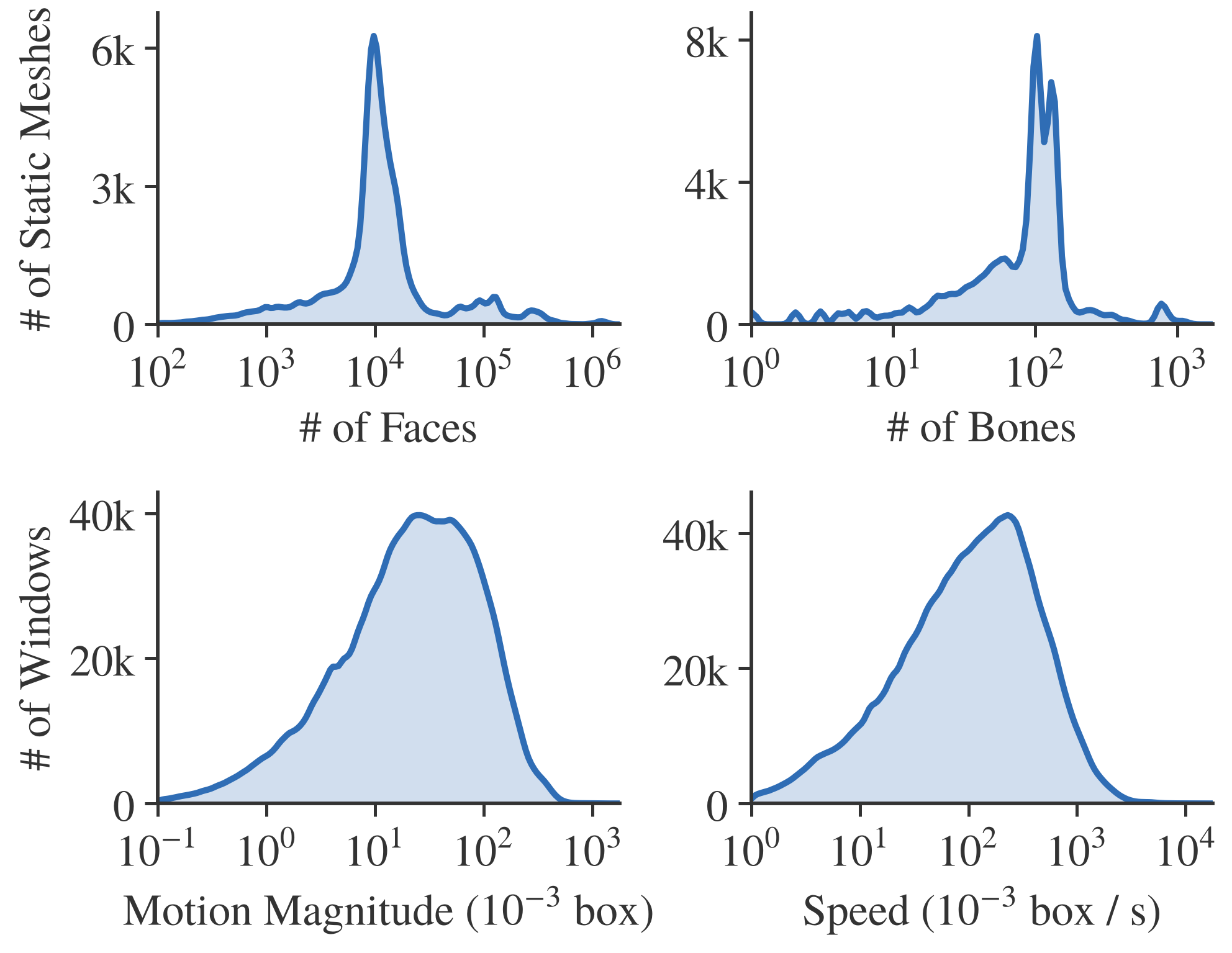} \\[-1pt]
    \small (a) Caption Verbs & \small (b) Caption Creatures & \small (c) Mesh \& Motion Distributions
  \end{tabular}%
  }
  \vspace{-8pt}
  \caption{\textbf{Dataset Statistics.} Font size in (a) and (b) reflects frequency in the text captions. In (c), face count and bone count are measured over static meshes, and motion magnitude and speed over training windows, all on logarithmic axes. All sequences are sampled at 30 frames per second. Motion magnitude and speed are measured in $10^{-3}$ of the bounding box side length, and speed is per second.}
  \label{fig:dataset_stats}
\end{figure*}

Tab.~\ref{tab:dataset_comparison} compares Horizon-1600h with existing 4D mesh datasets.
It has more than four times the duration of the largest one, and is the only dataset that provides all the annotations in the last three columns, which are illustrated in Fig.~\ref{fig:dataset_display_diagram}.
The captions cover a wide range of actions, from locomotion such as walk and run, to combat such as attack and swing, to daily actions such as sit, eat, and talk (Fig.~\ref{fig:dataset_stats}a).
They also cover a wide range of subjects, from persons and real animals to fantasy creatures and machines (Fig.~\ref{fig:dataset_stats}b).
The static meshes span several orders of magnitude in both face count and bone count, and the training windows span several orders of magnitude in both motion magnitude and speed (Fig.~\ref{fig:dataset_stats}c).
This range in both space and time is what allows Horizon4D to learn spatially and temporally complex motions.
We split the dataset by object. All clips of a held-out object are excluded from training, so the static meshes in our test set are never seen during training.

\subsection{Dataset Augmentation}
\label{app:dataset_augmentation}

We augment the static mesh of each object for two reasons.
The dataset contains millions of windows but only 115K objects, so its shapes are less diverse than its motions.
Besides, T-Voxels are defined on an axis-aligned grid, while a static mesh given at inference can face any direction.
We therefore mirror each static mesh, rotate it around the vertical axis by a multiple of 45 degrees, scale it along each axis by a factor between 0.8 and 1.2, and apply a smooth deformation.
The displacements are transformed by the same mirroring, rotation, and scaling, so that the motion stays consistent with the new shape, and each augmented static mesh is converted into T-Voxels offline.
When a static mesh is mirrored, we also swap left and right in its captions, while the other transformations leave the captions unchanged since their directions are relative to the object.
During training, an augmented static mesh is used with a probability of 0.3, and the original one otherwise.

\section{Implementation Details}
\label{app:implementation_details}

This section provides further details of T-Voxel representation (Sec.~\ref{app:t_voxel_repr_details}), T-Voxel VAE (Sec.~\ref{app:t_voxel_vae_details}), and T-Voxel Flow (Sec.~\ref{app:t_voxel_flow_details}), followed by experimental settings (Sec.~\ref{app:exp_set}).

\subsection{T-Voxel Representation Details}
\label{app:t_voxel_repr_details}

\textbf{Connected Components.} 
A 3D asset is typically stored as multiple meshes that artists create separately, such as the hand and the hammer in Fig.~\ref{fig:model_arch}a, and these meshes share no vertices.
Two faces are adjacent if they share a vertex, and a connected component is a maximal set of faces linked by this adjacency.
We write $c(f)\in\mathbb{Z}$ for the connected component of face $f$, so that token $i$ in Sec.~\ref{sec:t_voxel_repr} has $c_i = c(f_i)$.
This computation uses only the vertices and faces of the static mesh, so it applies to any input mesh, including the generated assets in Fig.~\ref{fig:advanced_gen_cap}.
Assets in existing 4D mesh datasets~\cite{wu2025animateanymesh,wang2026bimotion,chen2026motion,mou2026unimate} are created in the same way, but existing methods ignore this information, so T-Voxels require no additional supervision.
For example, we build T-Voxels on BIMO~\cite{wang2026bimotion} without any extra labels in Tab.~\ref{tab:ablation_vae_bimo}.

\textbf{T-Voxelization Details.}
We normalize the static mesh to a unit cube and take the occupied voxels of a grid of resolution $R$ following~\cite{xiang2026native}, where voxel $v$ covers a cell $\Omega_v$ of side $1/R$.
We split the faces $\mathcal{F}_v$ that intersect voxel $v$ by their connected components,
\begin{equation}
\mathcal{F}_{v,c} = \{\, f \in \mathcal{F}_v \mid c(f) = c \,\},
\end{equation}
and let $\mathcal{C}_v$ be the set of connected components with non-empty $\mathcal{F}_{v,c}$.
We measure the surface area of each of them inside the voxel by
\begin{equation}
a_{v,c} = \sum_{f \in \mathcal{F}_{v,c}} \mathrm{area}\left(f \cap \Omega_v\right),
\end{equation}
and create one token for each of the $\min(|\mathcal{C}_v|, K)$ connected components with the largest $a_{v,c}$, which gives $N = \sum_v \min(|\mathcal{C}_v|, K)$ tokens in total.
The token with the largest $a_{v,c}$ in each voxel is the one read by the encoder in Sec.~\ref{sec:t_voxel_vae}.
For a token $i$ created from $\mathcal{F}_{v,c}$, we set $\mathbf{p}_i = v$ and $c_i = c$, and place it at
\begin{equation}
\mathbf{x}^{s}_i = \left(\mathbf{p}_i + \mathbf{u}_i\right) / R,
\end{equation}
where the sub-voxel offset $\mathbf{u}_i \in [0,1]^3$ is solved as the dual vertex of~\cite{xiang2026native} from the faces $\mathcal{F}_{v,c}$ alone.
We then bind the token to the closest location on these faces,
\begin{equation}
\left(f_i, \mathbf{b}_i\right) = \mathop{\arg\min}_{f \in \mathcal{F}_{v,c},\; \mathbf{b} \in \Delta^2}
\Big\| \mathbf{x}^{s}_i - \sum\nolimits_{j \in f} b_j \mathbf{X}^{s}_j \Big\|_2 ,
\end{equation}
where $\Delta^2$ is the set of barycentric weights, i.e., non-negative weights that sum to one.
Given $f_i$ and $\mathbf{b}_i$, Eq.~\eqref{eq:traj} yields the trajectory $\mathbf{d}_i$ of the token.

\textbf{From Tokens back to Vertices.}
Eq.~\eqref{eq:traj} is linear in the vertex displacements, so for each frame $t$ we have
\begin{equation}
\mathbf{D}_t = \mathbf{B}\,\mathbf{U}_t,
\end{equation}
where $\mathbf{U}_t \in \mathbb{R}^{V\times 3}$ stacks the vertex displacements, $\mathbf{D}_t \in \mathbb{R}^{N\times 3}$ stacks the token displacements, and $\mathbf{B} \in \mathbb{R}^{N\times V}$ is a sparse matrix with $B_{i,j} = b_{i,j}$ for the three vertices $j$ of $f_i$.
Given the decoded token displacements $\hat{\mathbf{D}}_t$, we recover the vertex displacements by
\begin{equation}
\hat{\mathbf{U}}_t = \mathop{\arg\min}_{\mathbf{U}}\;
\big\| \mathbf{B}\mathbf{U} - \hat{\mathbf{D}}_t \big\|_F^2 + \gamma \big\| \mathbf{G}\mathbf{U} \big\|_F^2 ,
\end{equation}
where each row of $\mathbf{G}$ takes the difference between a vertex and a weighted average of its neighbors on the static mesh, and $\gamma$ is a small weight.
This smoothness term also determines the vertices that carry no token, so the input mesh can be denser than the voxel grid.
Since $\mathbf{B}$ and $\mathbf{G}$ depend only on the static mesh, we factorize the system once per asset and reuse it for all frames.
The faces $\mathcal{F}$ are kept unchanged, so the output is the input mesh with its original topology.

\subsection{T-Voxel VAE Details}
\label{app:t_voxel_vae_details}

\textbf{Temporal Basis.}
The basis $\boldsymbol{\Psi}$ is shared by all segments and indexed by the local frame $\tau$ of a segment, which runs from $-F/2$ to $F/2-1$.
Its $k$-th column $\boldsymbol{\psi}_k$ is a constant or a sinusoid,
\begin{equation}
\boldsymbol{\psi}_k(\tau) \propto
\begin{cases}
1, & k = 0, \\
\sin(2\pi q \tau / F), & k = 2q-1, \\
\cos(2\pi q \tau / F), & k = 2q, \\
\cos(\pi \tau), & k = F-1,
\end{cases}
\end{equation}
where $q = 1, \dots, F/2-1$ and each column is scaled to unit norm.
The constant column carries the offset of a token from its static position that is shared by all frames of the segment.
The remaining columns are ordered from low to high frequency, so slow movements fall into the leading channels of $\tilde{\mathbf{d}}_i$ and fast details fall into the trailing ones.
The encoder applies $\boldsymbol{\Psi}^{\top}$ to its input trajectories and the readout applies $\boldsymbol{\Psi}$ to its output in Eq.~\eqref{eq:readout}, so the network operates on wave coefficients on both sides.

\textbf{Token Pooling in VAE Encoder.}
In Sec.~\ref{sec:t_voxel_vae}, the encoder reads the token with the largest surface area when a voxel holds several tokens.
This is a pooling operation over the tokens of a voxel, which reduces them to one so that the input is a standard sparse 3D grid.
Specifically, we compute the surface area $a_{v,c}$ of every token in the voxel as in Appendix~\ref{app:t_voxel_repr_details} and keep the token with the largest one.
The coefficients $\tilde{\mathbf{d}}_i$ of the kept token, together with a few summary statistics of $\mathbf{d}_i$, are mapped by an MLP to the feature of the voxel.
Keeping one token per voxel is sufficient because the encoder only needs to capture the motion of each connected component, not of each token.
The motion within a connected component is continuous, so a token that is not kept moves almost the same as the tokens of its component in the neighboring voxels.
These neighbors are kept by the encoder, since a connected component typically has the largest area in most of the voxels it passes through and shares voxels with other components only where they touch.
Each latent further covers a block of fine voxels, so it gathers the motions of all connected components inside this block.
Which token follows which motion is then decided by the decoder through $c_i$ in Eq.~\eqref{eq:compfeat}, which is known from the static mesh.

\textbf{Network Architecture.}
Both the encoder and the decoder are built from sparse 3D convolutional blocks, each of which applies a convolution, a normalization layer, and an MLP with a residual connection.
Let $\mathcal{V}^{(S)}$ be the voxels occupied by the tokens and $\mathcal{V}^{(\ell-1)} = \{\lfloor v/2 \rfloor \mid v \in \mathcal{V}^{(\ell)}\}$ be their parents at the coarser resolutions, all of which are given by $\mathbf{p}$.
To halve the resolution, the encoder stacks the features of the eight children of each parent voxel $u \in \mathcal{V}^{(\ell-1)}$ into channels,
\begin{equation}
\mathbf{y}^{(\ell-1)}_{u} = \big[\, \mathbf{y}^{(\ell)}_{2u+\delta} \,\big]_{\delta \in \{0,1\}^3},
\end{equation}
where $\mathbf{y}^{(\ell)}_{v}$ is the encoder feature of voxel $v$ and is set to zero if $v \notin \mathcal{V}^{(\ell)}$.
The decoder reverses this step by splitting the channels of each parent into eight equal chunks and assigning them to its children,
\begin{equation}
\mathbf{h}^{(\ell)}_{2u+\delta} = \big[\, \mathbf{h}^{(\ell-1)}_{u} \,\big]_{\delta}, \qquad 2u+\delta \in \mathcal{V}^{(\ell)},
\end{equation}
where $[\cdot]_{\delta}$ takes the chunk of child $\delta$.
Only the children in $\mathcal{V}^{(\ell)}$ receive features, so the decoder restores exactly the occupied voxels of the static mesh without predicting occupancy.
The decoder keeps its voxel features $\mathbf{h}^{(\ell)}_{v}$ at all $S$ resolutions, which are used by the Multi-Scale Readout in Eq.~\eqref{eq:multiscale}.
Each resolution has its own readout MLP whose output layer is initialized to zero, so every token starts from its static position at the beginning of training.
The encoder and the decoder are connected only through the latent, so the latent carries all the motion information needed.

\textbf{Training Objectives.}
In Sec.~\ref{sec:t_voxel_vae}, each resolution of the Multi-Scale Readout is supervised on the residual left by the coarser ones.
For resolution $\ell$, this residual is
\begin{equation}
\mathbf{r}^{(\ell)}_i = \mathbf{d}_i - \mathrm{sg}\Big[\sum\nolimits_{k<\ell} \lambda_k \hat{\mathbf{d}}^{(k)}_i\Big],
\end{equation}
where $\mathrm{sg}[\cdot]$ stops the gradient, so each resolution only learns what the coarser ones leave.
The multi-scale loss compares the output of each resolution with its residual,
\begin{equation}
\mathcal{L}_{\text{ms}} = \sum_{\ell=1}^{S} \frac{1}{\lambda_\ell} \big\| \lambda_\ell \hat{\mathbf{d}}^{(\ell)}_i - \mathbf{r}^{(\ell)}_i \big\|_1 ,
\end{equation}
where the factor $1/\lambda_\ell$ balances the resolutions.
On the final output $\hat{\mathbf{d}}_i$, we apply L1 losses on positions, velocities, and accelerations,
\begin{equation}
\mathcal{L}_{n} = \big\| \Delta^{n} \hat{\mathbf{d}}_i - \Delta^{n} \mathbf{d}_i \big\|_1, \qquad n = 0, 1, 2,
\end{equation}
where $\Delta$ is the difference between consecutive frames.
We further match the standard deviation of each trajectory over the segment with an L1 loss, which encourages the decoded motion to keep the magnitude of the ground truth.
The edge loss penalizes errors that differ between neighboring tokens $(i,j) \in \mathcal{E}$ on the surface,
\begin{equation}
\mathcal{L}_{\text{edge}} = \sum_{(i,j) \in \mathcal{E}} \rho\big( (\hat{\mathbf{d}}_i - \mathbf{d}_i) - (\hat{\mathbf{d}}_j - \mathbf{d}_j) \big),
\end{equation}
where $\rho$ is the smooth L1 function.
The normal loss aligns the normals of the triangles $f \in \mathcal{T}$ formed by neighboring tokens,
\begin{equation}
\mathcal{L}_{\text{normal}} = \sum_{f \in \mathcal{T}} \big( 1 - \langle \hat{\mathbf{n}}_f, \mathbf{n}_f \rangle \big),
\end{equation}
where $\hat{\mathbf{n}}_f$ and $\mathbf{n}_f$ are the unit normals computed from the decoded and the ground-truth token positions.
Together with a KL term on $\mathbf{z}_{\text{traj}}$, the total loss is a weighted sum of these terms.

\textbf{Optimization.}
We train the VAE with Muon~\cite{jordan2024muon}, which replaces the update of each weight matrix by its orthogonalized momentum, and use AdamW~\cite{loshchilov2017fixing} for the remaining parameters, i.e., normalization layers, biases, and output layers.
Muon is defined for matrices, while the weight of a sparse 3D convolution with kernel size $\kappa$ has the shape $C_{\text{out}} \times \kappa \times \kappa \times \kappa \times C_{\text{in}}$.
Following~\cite{jordan2024muon}, we flatten it into a matrix with $P = C_{\text{out}}$ rows and $Q = \kappa^3 C_{\text{in}}$ columns, orthogonalize the momentum of this matrix by Newton-Schulz iterations, and reshape the result back.
Following~\cite{liu2025muon}, the step size of each matrix is scaled by its flattened shape,
\begin{equation}
\eta_{P \times Q} = c\, \eta \sqrt{\max(P, Q)},
\end{equation}
where $\eta$ is the base learning rate and $c$ is a constant, so that the update of each element is comparable to that of AdamW.
Since the orthogonalized update has a fixed magnitude regardless of the gradient, a zero-initialized layer would move at the full step size from the start, so we warm up the learning rate whenever such layers are introduced.

\subsection{T-Voxel Flow Details}
\label{app:t_voxel_flow_details}

\textbf{Mask and Given Latents.}
In Sec.~\ref{sec:t_voxel_flow}, the mask $\boldsymbol{\mu} \in \{0,1\}^{M}$ marks each latent of a window as either given or to be generated.
Each entry $\mu_m$ is broadcast to the $L$ voxels of the $m$-th latent and concatenated as one extra channel with the noisy latent and the static latent.
During training, with a fixed probability we keep the leading latent of the window clean and set $\mu_1 = 1$, while the other latents are noised as usual.
The loss is then computed only on the latents to be generated,
\begin{equation}
\mathcal{L}_{\text{flow}} = \sum_{m=1}^{M} (1 - \mu_m) \big\| \mathbf{v}^{(m)} - \mathbf{v}^{(m)}_{\star} \big\|_2^2 ,
\end{equation}
where $\mathbf{v}^{(m)}$ and $\mathbf{v}^{(m)}_{\star}$ are the predicted and the target velocities of the $m$-th latent.
During sampling, only the latents to be generated are updated, while the given latent stays fixed at its clean value.
The mask is necessary because all latents of a window share the same flow time $t$, so the network cannot otherwise tell a clean latent from a noisy one.
With it, the same network can either generate a whole new window or continue from a given starting latent.

\textbf{Long Sequence Generation.}
To generate sequences longer than a single window, we proceed window by window as described in Sec.~\ref{sec:t_voxel_flow}.
Each new window takes the last latent of the previous window as its given latent and has its own text prompt.
Each training sample is a single window of $M \times F$ frames paired with one caption, and such a short window typically contains one simple action.
The text embedding of this caption is shared by all $M$ latents of the window through cross-attention.
At inference, we provide a sequence of prompts, one for each window.
The initial window is generated with $\boldsymbol{\mu}{=}\mathbf{0}$, and every later window copies the last latent of the previous window into its leading position and sets $\mu_1{=}1$.
The given latent carries the pose and the motion at the end of the previous action, while the prompt describes the next action, so the network generates the transition between them.
A temporally complex motion is thus composed from a sequence of simple prompts.
After all windows are generated, the latents are decoded jointly by the T-Voxel VAE regardless of the sequence length, so the Inter-Latent Mixer in Eq.~\eqref{eq:mixer} sees the true previous and next latents at every boundary, including those between windows.

\subsection{Experimental Settings}
\label{app:exp_set}

T-Voxels use a grid resolution of $R{=}512$ with up to $K{=}8$ tokens per voxel, and all sequences are sampled at 30 frames per second.
The T-Voxel VAE folds $F{=}16$ frames into one segment, reads out at $S{=}5$ resolutions from $32^3$ to $512^3$, and outputs latents with $C_z{=}24$ channels.
It is trained with a learning rate of $10^{-4}$ and a batch size of 12 segments per GPU for 350k steps, after which the Inter-Latent Mixer is trained for another 50k steps.
For Muon, we use a momentum of 0.95, five Newton-Schulz iterations, and $c{=}0.2$.
The T-Voxel Flow generates $M{=}4$ latents per window, i.e., 64 frames, and takes the text embeddings from a frozen Qwen3-VL-Embedding-2B model~\cite{qwen3vlembedding}.
It is trained with the same optimizer, a learning rate of $10^{-4}$, a weight decay of 0.01, and a batch size of 8 windows per GPU for 350k steps, and we use the exponential moving average of its weights with a decay of 0.9999.
During training, the leading latent is given with a probability of 0.2 and the text prompt is dropped with a probability of 0.1.
We sample with 50 Euler steps and a classifier-free guidance scale of 1.5, which is applied only at flow times $t \geq 0.7$.
For efficiency, we build on the sparse convolution backend of~\cite{xiang2026native} and write fused Triton kernels for the layer normalization, the Multi-Scale Readout, the multi-scale, edge and normal losses, and the inter-latent attention of the T-Voxel Flow.

\section{Limitations \& Future Work}
\label{app:limit_and_future}

Horizon4D currently takes text prompts as the only condition for generation.
Videos are a complementary condition that can specify a motion in finer detail.
Future work could extend the T-Voxel Flow to video conditions, which would give users more precise control over the generated motion.

\begin{figure*}[p]
\centering
\fbox{\begin{minipage}{0.98\textwidth}
\scriptsize
\setlength{\parskip}{2pt}
You write English text controls for a reference-conditioned 3D motion generator. The generator already receives the character's 3D shape, so the text mainly controls the MOTION. Characters come from many sources: real animals, people and humanoids, fantasy monsters, robots and machines, dragons, insects, fish, and animated objects. Do not assume the character is an animal.

\textbf{IMAGES:} three synchronized contact sheets of one motion window. Sheet A is the FRONT view, Sheet B shows the character's own LEFT side, Sheet C shows its own RIGHT side; these labels describe the character's facing at the MIDDLE pose (fid32), so a character that turns during the window faces other directions in the earlier and later tiles. Each sheet has nine poses labeled fid00, fid08, fid16, fid24, fid32, fid40, fid48, fid56, fid63, from earliest to latest in row-major order. The body is re-centered in every tile, so tile placement is page layout, not travel. Compare all three sheets. Ignore borders, labels, lighting, background, and static appearance.

\textbf{CONTEXT FROM CODE} (fields may be ``none''):

\quad-- \texttt{subject\_noun}: the noun you must use for this character.

\quad-- \texttt{body\_layout}: its movable parts. Use matching ordinary body-part words: arms, hands, legs, feet, front legs, hind legs, wings, tail, head, neck, jaws, fins, tentacles, or mechanical parts.

\quad-- \texttt{clip\_label\_words}: words cleaned from the name of the FULL source clip. They are the clip's theme, not a description of this window. They may name an action (attack, bite, death, sit, eat, fly, cast, cheer, hit, turn), a phase (start, loop, end), or internal jargon to ignore. When window\_in\_clip says this window is the beginning or the middle of a longer clip, the labeled outcome may happen after the window: write only what the poses show, at most its onset (``stagger and begin to fall'', ``wind up for a strike''), never the outcome you cannot see (``collapse to the ground'', ``land the hit''). A label action is allowed in full only when the poses show it completed. Translate jargon into ordinary words and never copy IDs, names, or jargon.

\quad-- \texttt{window\_in\_clip}: which part of the full clip this window covers. The labeled action may lie outside this window.

\quad-- \texttt{elapsed\_seconds}: the real duration of this window.

\quad-- \texttt{root\_travel}: measured by code from the root trajectory, which the images do NOT show (every tile is re-centered): how far the whole body moves over the window, in body lengths, split into forward/backward, left/right, and up/down relative to the character's facing at the START of the window (a character that walks forward while turning right travels forward and to the right). Use it to decide between ``walk forward'' and ``walk in place'', and to state travel the images cannot show.

\quad-- \texttt{yaw\_change}: the change of the character's facing over the window in degrees, measured by code from the geometry; positive means the character turns toward its own left, negative toward its own right; about 180 means it ends up facing backward, about 360 means a full spin.

The images decide; these numbers are hints computed by code. When a number clearly contradicts what the poses show, follow the poses and ignore the number. Small values (a few degrees, a fraction of a body length) mean nothing worth mentioning.

\textbf{WRITE TWO CAPTIONS} for the whole window:

\quad 1. \texttt{caption\_short}: an actor-free command of 1 to 12 words. Begin with an action verb. Do not include the subject noun, ``it'', or any actor. Prefer the shortest canonical command that keeps the useful control, such as ``walk forward'', ``turn left'', ``bite forward'', ``collapse to the ground'', ``flap the wings'', or ``stand still''. Never pad it to make it unique.

\quad 2. \texttt{caption\_precise}: present-tense, 20 to 50 words, beginning with ``A'' or ``An'' followed by subject\_noun exactly. Use the same primary action as caption\_short, then add the most discriminative supported details: direction, amplitude, speed, the limbs that move, and the ending posture. Match the structure to the motion: a single simple action gets one sentence of about 20 to 30 words; a window with several distinct phases (for example wind-up, strike, recoil, recovery) must be written in time order with ``first ... then ... finally ...'' and may use the full 50 words. Never pad a simple motion to reach the limit.

\textbf{ACTION WORDS:} name the action the way a user would ask for it, for example walk, run, trot, gallop, crawl, slither, swim, fly, hover, glide, flap the wings, jump, leap, land, dodge, roll, turn, look around, sniff, eat, drink, graze, attack, strike, swing, slash, stab, punch, kick, bite, claw, stomp, charge, sweep the tail, block, recoil, flinch, stagger, get knocked down, fall, collapse, die, get up, crouch, sit, kneel, lie down, sleep, stretch, shake, roar, howl, taunt, cheer, wave, dance, gesture while talking, cast a spell, throw, lift, idle, breathe, or stand still. A verb that implies an unseen cause or effect, such as cast a spell, get hit, eat, or roar, needs a compatible clip label or a pose that shows it unmistakably. Otherwise describe the visible body motion, such as ``thrust both hands forward'', ``recoil backward'', ``lower the head to the ground'', or ``open the jaws''.

\textbf{GROUNDING:} the poses decide what moves, when, how much, and the ending posture. Do not invent props, targets, opponents, projectiles, visual effects, terrain, water, food, sounds, emotions, or intent. A weapon or tool that is visibly part of the model may be named plainly, such as ``swing the sword'' or ``raise the shield''. Root translation has been removed from the images; use root\_travel for it. When the body clearly travels, say so with ordinary locomotion words in both captions, for example ``walk forward'', ``fly forward and upward'', ``leap forward'', ``drift backward'', ``sidestep to the left''; when the poses show a gait or stroke but the body stays in place, say ``in place'', for example ``run in place'' or ``flap the wings in place''. Never claim a route, a destination, or a distance in exact units. Turns: name the direction as the character's own left or right; say ``turn around'' for about a half turn and ``spin around'' for a full circle. Left and right always mean the character's own sides, never screen sides. Use ``left'' and ``right'' only as directions or sides, never as a verb or in idioms such as ``right away'' or ``all right'', so a mirrored copy of the motion can swap them exactly.

\textbf{SEMANTIC READING:} when the pose sequence itself makes the situation clear, describe it the way a user would ask for it, and prefer that wording in caption\_short: ``give a speech'' for a standing figure gesturing outward with both hands, ``get hit from the right'' for a body that jerks away from its right side and recovers, ``pace while thinking'' for slow steps with a hand at the chin, ``dodge to the left'', ``celebrate'', ``threaten'', ``beg''. In caption\_precise state the visible motion first and attach the reading with ``as if'' (``... raising both arms as if addressing a crowd''). Use a reading only when the poses support it strongly; when they do not, stay with plain motion words. Never add objects, other characters, terrain, or effects beyond what the reading itself implies.

\textbf{LOW MOTION:} if almost nothing moves, say so with a useful control such as ``stand still'', ``hold the pose'', ``idle with slight breathing'', or ``lie still'', or name the one small moving part, such as ``twitch the tail''. Do not exaggerate small motion.

\textbf{NEVER WRITE} numbers of any kind in the captions: no degrees, no body lengths, no seconds, no counts of steps or flaps, no digits. Turn the numeric hints into words: ``turn slightly'', ``quarter turn'', ``turn around'', ``spin around once'', ``a short distance'', ``several steps''.

\textbf{NEVER WRITE}: franchise, character, or faction names; IDs; clip-label jargon; sex, age, color, clothing, or material; the words image, view, camera, frame, tile, sheet, fid, label, or metadata.

Silently check that the action is supported by the poses, the direction is correct, the word limits hold, subject\_noun is used exactly, and the two captions agree. Output JSON only.
\end{minipage}}
\caption{
\textbf{Caption Text Prompt.} The main system prompt given to the VLM to caption each window.
}
\label{fig:caption_prompt}
\end{figure*}

\end{document}